\documentclass[letterpaper]{article} %
\usepackage{aaai2027}  %
\usepackage[hyphens]{url}  %
\usepackage{graphicx} %
\usepackage{natbib}  %
\usepackage{caption} %
\usepackage{subcaption} %
\DeclareCaptionStyle{ruled}{labelfont=normalfont,labelsep=colon,strut=off} %
\usepackage{algorithm}
\usepackage{algpseudocode}
\usepackage{amsmath,amssymb}
\usepackage{amsthm}

\usepackage{booktabs}
\usepackage{multirow}
\newcommand{\twoline}[1]{\begin{tabular}[c]{@{}c@{}}#1\end{tabular}}
\newcommand{\twolinel}[1]{\begin{tabular}[c]{@{}l@{}}#1\end{tabular}}
\usepackage{tikz}
\usetikzlibrary{arrows.meta,positioning,fit,backgrounds,calc}
\usepackage{xcolor}
\usepackage{microtype}
\usepackage{cleveref}
\usepackage{xspace}
\newcommand{\methodname}{DreamPrint\xspace} %
\definecolor{stepnavy}{RGB}{23,54,107}
\newcommand{\stepnum}[1]{\tikz[baseline=(c.base)]\node[circle,fill=stepnavy,text=white,inner sep=0.7pt,font=\scriptsize\bfseries](c){#1};}
\crefname{section}{Section}{Sections}
\Crefname{section}{Section}{Sections}
\crefname{subsection}{Section}{Sections}
\Crefname{subsection}{Section}{Sections}
\crefname{table}{Table}{Tables}
\Crefname{table}{Table}{Tables}
\crefname{figure}{Figure}{Figures}
\Crefname{figure}{Figure}{Figures}
\crefname{equation}{Equation}{Equations}
\Crefname{equation}{Equation}{Equations}
\crefname{proposition}{Proposition}{Propositions}
\Crefname{proposition}{Proposition}{Propositions}
\crefname{corollary}{Corollary}{Corollaries}
\Crefname{corollary}{Corollary}{Corollaries}
\crefname{appendix}{Appendix}{Appendices}
\Crefname{appendix}{Appendix}{Appendices}
\title{Provenance Tracing for World Models: Was This Agent Trained in My World Model?}
\author{
    Bihe Zhao\textsuperscript{\rm 1},
    Xun Wang\textsuperscript{\rm 1},
    Franziska Boenisch\textsuperscript{\rm 2,\rm 3,\rm 4}\thanks{Work was done at CISPA.},
    Adam Dziedzic\corresponding\textsuperscript{\rm 1}
}
\affiliations{
    \textsuperscript{\rm 1}CISPA Helmholtz Center for Information Security\\
    \textsuperscript{\rm 2}TU Munich, \textsuperscript{\rm 3}Fraunhofer AISEC, \textsuperscript{\rm 4}Munich Center for Machine Learning\\
    \{bihe.zhao,xun.wang,adam.dziedzic\}@cispa.de, franziska.boenisch@tum.de
}

\begin{document}
\maketitle

\begin{abstract}
World models have become foundational environments for agent training, as training in imagination is more efficient than collecting expensive real-world interactions. However, no existing mechanism can verify whether a deployed agent originated from a specific world model.  We propose \methodname, the first method to trace agents to the world model they were trained in. We watermark the world model by planting key-dependent signals into the policies of agents trained inside it. The watermark can later be recovered by querying the agent alone to determine whether the agent was trained in a given world model. To embed the watermark, the owner of a world model uses a secret key to select certain latent states, referred to as \emph{anchor latents}, and pairs each anchor latent with an \emph{anchor action}. The world model is then slightly biased whenever an agent takes the anchor action near an anchor latent. Through ordinary reinforcement learning, the agent absorbs a preference for the anchor actions near those latents. 
We evaluate our method across five state-of-the-art world models and obtain high detection rates at low false-positive rates, while retaining the task performance of the marked agents. Our code is available at \url{https://github.com/sprintml/DreamPrint}.
\end{abstract}

\section{Introduction}
\label{sec:intro}

Training agents inside \emph{world models} has become a central paradigm in
reinforcement learning. Since collecting real interactions is slow and expensive, a generative
model of the environment is learned from real interactions and the agent then trains on rollouts imagined
by that model \citep{ha2018worldmodels, dreamerv3, drama2025, twister2025, hi2026}.
Imagined rollouts can be generated in unlimited quantity at a fraction of the cost of real
interaction, making the world model a reusable tool that can train any number of agents without further data collection. The paradigm is now moving into industry,
with interactive world models such as Genie~3 \citep{genie3} and the Cosmos world
foundation models \citep{cosmos2025}.

Training agents inside a served world model creates a new traceability problem. If a served world model is later found to be flawed, for instance through data poisoning \citep{rathbun2026targeting}, a systematic bias in its learned dynamics \citep{wimle2026,park2026scalable}, or safety relevant prediction errors found after release \citep{imgrund2026false}, every agent trained in it may have inherited the flaw. The world model is also the owner's expensive asset, whereas agents are cheap to train once the world model is available, and a customer can redeploy, resell or integrate an agent into another product. In both cases, the owner needs to know which deployed agents were trained in its world model. The agent itself offers no direct evidence, since it keeps neither the weights of the world model nor the ability to reproduce its outputs.
The owner thus faces a provenance question: \emph{Was this agent trained inside my world model?}

Existing methods of watermarking or fingerprinting cannot answer this question, because they protect an agent that the owner itself produced. \emph{Agent watermarking} embeds a signal into an agent its owner trains and controls \citep{amir2025conoco,behzadan2019sequential,chen2021temporal}, and \emph{agent fingerprinting} detects copies or modifications of an owner-produced agent \citep{tekgul2023flare}. In our targeted setting, the owner's asset is the world model, not an agent. The suspect is a new agent the customer trained from the world model, so the question concerns its training environment rather than the agent itself. Since the owner controls only the world model during training and can only query the suspect at audit time, provenance evidence has to be placed in the served world model so that the customer's own training carries it into the agent and leaves it detectable from the deployed agent's actions alone.

We propose \methodname, built on the insight that the agent's own training propagates a keyed signal from the served world model into its behavior (\cref{fig:method}). A secret key selects anchor latents paired with anchor actions, and the served model biases the agent towards each anchor action near its anchor latent. This behavior can be planted through a reward bonus (reward-based embedding) or, when the customer supplies its own reward, by redirecting the transition to a key-derived beacon (dynamics-based embedding). An agent trained with standard imagination-based reinforcement learning inside this marked model learns a preference for the anchor actions. The direct audit probes this preference by querying the agent at the anchor latents, while for auditors with less access, the observation audit shows observations instead of latent states and the trajectory audit records the actions the agent samples on its own rollouts in the unmarked world model. Each audit is a one-sided test against a wrong-key null computed for the suspect itself.

We evaluate how reliably \methodname identifies agents trained through the marked
service on five world-model backbones across eight tasks, covering state-space, transformer,
flow-matching, and diffusion architectures. The
results show that \emph{(1)} both the reward-based and the dynamics-based embedding achieve high detection rates under
the direct audit and the trajectory audit, and the reward-based embedding also under the observation audit, \emph{(2)} on all five backbones, marked
agents retain high performance compared to clean-control agents, and \emph{(3)} the watermark is robust against policy distillation, and most marked agents
remain detectable after a short clean-reward fine-tuning.

Our contributions are summarized as follows:
\begin{enumerate}
\item We are the first to formulate and address the problem of
determining whether a suspect agent was trained using the owner's served world model.

\item We develop a keyed-anchor method that
embeds a keyed signal in the served world model and propagates a behavioral trace into the trained
agent's policy. The signal is introduced through either a reward-based or a dynamics-based
embedding, and can be audited via different access to the agents. 

\item We evaluate the method on five world-model backbones, showing that our method achieves high detection rate and robustness, while retaining good agent performance and low false positive rates.
\end{enumerate}

\section{Related Work}
\label{sec:related}

\paragraph{World Models.}
A world model is a learned generative simulator that predicts how an environment changes under an action~\citep{ha2018worldmodels} and, in the models we study, the resulting reward~\citep{dreamerv3,twister2025}.
An agent is trained inside the model on imagined rollouts, sequences of predicted states and rewards generated without interaction with the real environment.
We evaluate four architecture families: transformers \citep{storm2023,twister2025}, Mamba-based state-space models \citep{drama2025}, diffusion models \citep{hi2026} and flow-matching models \citep{dreamer4}.
Further designs include recurrent state-space, transformer and diffusion models \citep{dreamerv3,robine2023twm,diamond2024} and tokenized, masked and video-generation world models \citep{micheli2024deltairis,emerald2025,wu2024ivideogpt,guo2025mineworld,genie3,cosmos2025}.

\paragraph{Agent Watermarking.}
An agent watermark is a signal embedded on purpose in the agent's policy so that a verifier can later establish the agent's ownership from its behavior.
Existing methods build the watermark from trigger states \citep{behzadan2019sequential,chen2021temporal} or remotely observable behavior \citep{amir2025conoco}, and extend to LLM and vision-language-action agents \citep{huang2026agentmark,seqbehav2026,agentguide2025,liu2026vlawatermark} and to agent memory \citep{memmark2026}.
These methods verify an artifact that its owner trains and distributes.
Among fingerprinting and dataset methods, FLARE \citep{tekgul2023flare} probes a suspect agent with adversarial masks computed against the verifier's own reference agent, ORL-Auditor \citep{du2024orlauditor} audits whether an agent was trained on a protected offline reinforcement learning dataset, and ActHook \citep{meng2026acthook} marks training trajectories to detect their use.
However, no existing method can trace an agent to the source world model that it was trained in.

\paragraph{Poisoned Environments and Backdoors.}
Environment poisoning \citep{rakhsha2020poisoning,rakhsha2021poisoning} and backdoors \citep{ma2025unidoor,baffle2024,backdoorl2021,temporalpattern2022} change agent behavior by modifying training environments, data or rewards, and defenses detect and remove such backdoors \citep{policycleanse2023}. Neither tests where an agent was trained.
Backdoors also watermark pretrained models \citep{gu2022plmbackdoor,sslguard2022,sslwm2023}, and marked training data can stay detectable in models trained on them \citep{sablayrolles2020radioactive,sander2024radioactive,meintz2025radioactive}, which can provide evidence of dataset use \citep{wei2024membership,cui2025fictitious,dataset2026protection,trace2025dataset}.
In these works a distributed model or imitated data carry the mark, while here the customer's agent acquires it from a served environment through reinforcement learning under the customer's own reward.
Such works focus on how to embed a biased behavior into a certain model by modifying its training data or environments, but do not study how such behaviors can be planted through a world model.

\section{Preliminaries}
\label{sec:prelim}

\subsection{World Models and Agent Training}

\paragraph{World models and agents.} A world model $M$ describes the environment in a learned latent
space $\mathcal Z$. Its encoder maps an observation to a \emph{latent state} $z\in\mathcal Z$. Its
transition model gives the distribution $P_M(z'\mid z,a)$ of the \emph{next latent state} $z'$ after an
action $a\in\mathcal A$ in latent state $z$. This step from $z$ to $z'$ is a \emph{transition}. Its reward head
predicts the reward $r(z,a,z')$ of each transition. An agent acts through its policy $\pi(a\mid z)$, a
conditional distribution over actions given the latent state.

\paragraph{Imagination-based training.} Starting from a latent state, alternately sampling
$a\sim\pi(\cdot\mid z)$ and $z'\sim P_M(\cdot\mid z,a)$ produces an \emph{imagined rollout}, a sequence of
transitions that the reward head scores without any step in the real environment. Its latent states
are \emph{imagined latent states}. Imagination-based reinforcement learning
\citep{dreamerv3} trains the agent's policy and a value function with an
actor and a critic on imagined rollouts of horizon $H$ whose start latent states are drawn from a buffer.
Some implementations collect real experience to refresh these start latent states. In the protocol we study,
the actor and the critic are updated only from imagined rollouts, so every reward the agent learns
from is computed by the world model, which the owner of the world model controls.

\begin{figure*}[t]
\centering
\includegraphics[width=0.99\textwidth]{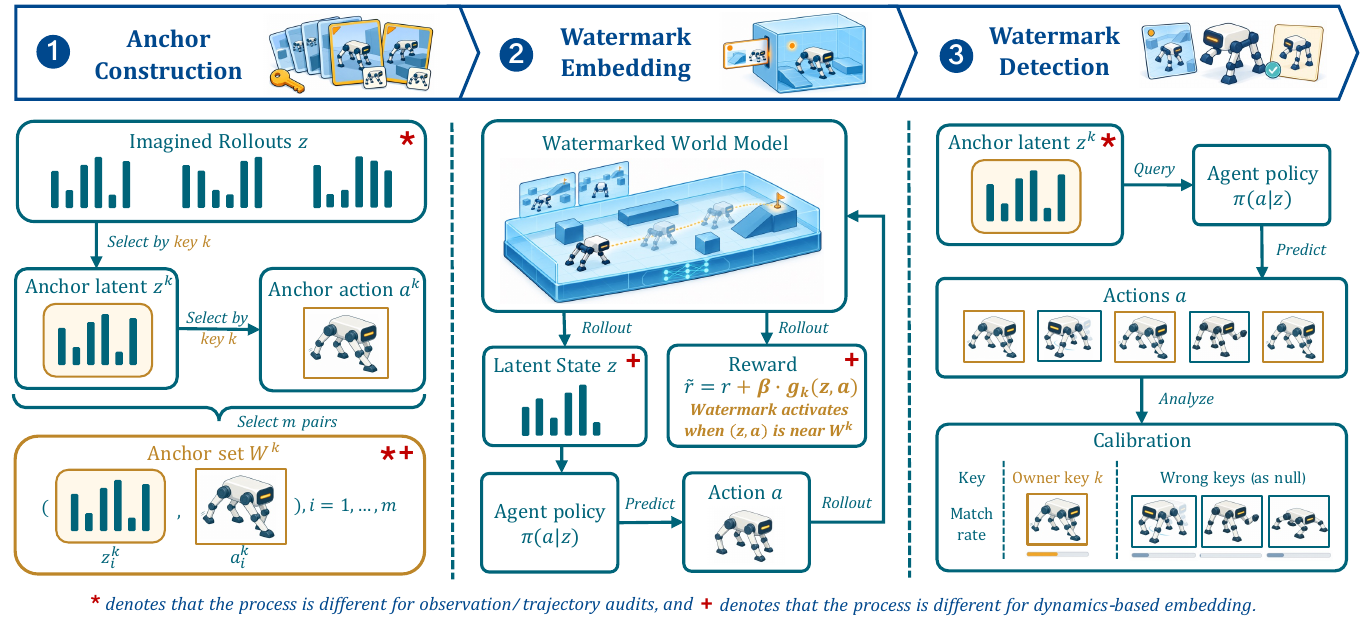}
\caption{\textbf{Watermarking an agent trained in a world model.} The figure shows the default
configuration of \methodname, with the reward-based watermark embedding
and the direct audit. \stepnum{1}~The secret key $k$ selects anchor latents $z_i^k$ from imagined
rollouts of the world model $M$ and assigns each an anchor action $a_i^k$. These pairs form the
anchor set $\mathcal W^k$. \stepnum{2}~The owner serves $M$ with a reward that contains a bonus
$\beta$ whenever the agent takes the anchor action near its anchor latent. A customer without
knowledge of the key trains its agent in this served world model. \stepnum{3}~The auditor queries
the agent's policy at the anchor latents and compares the probability of the anchor actions under
the owner's key with its values under wrong keys. Steps marked $\ast$ differ for the observation
and trajectory audits (\cref{sec:stricter}), and steps marked $+$ differ for the dynamics-based embedding
(\cref{sec:method-dynamics}).}
\label{fig:method}
\end{figure*}

\subsection{Problem Formulation}
\label{sec:threat}

\paragraph{Threat model.} We consider three parties. The \emph{owner} trains a world model $M$,
freezes its parameters, and serves it to customers. The \emph{customer} uses the
service to train the policy $\pi$ of its agent by imagination-based reinforcement learning, with its
own policy architecture, learning algorithm, and task reward $r(z,a,z')$, which need not be known to
the owner. The \emph{auditor} is the owner or a party that the owner authorizes. The auditor holds
the secret key and later tests whether a deployed agent, the \emph{suspect}, was trained in $M$.

Given an imagination horizon $H$ and a discount factor $\gamma$, the customer optimizes
\begin{equation}
\begin{gathered}
J_M(\pi)=\mathbb{E}\!\left[\textstyle\sum_{t=0}^{H-1}\gamma^t\,r(z_t,a_t,z_{t+1})\right],\\
a_t\sim\pi(\cdot\mid z_t),\qquad z_{t+1}\sim P_M(\cdot\mid z_t,a_t),
\end{gathered}
\end{equation}
with a standard training loop. The provenance task is to decide whether a suspect agent was trained
in $M$.

\paragraph{Embedding access.} The owner changes only what the service returns, not the parameters
of $M$. If the owner serves the reward, it can modify that reward, which gives the
\emph{reward-based embedding}. If the customer supplies its own reward, the owner can modify only the
served transitions, which gives the \emph{dynamics-based embedding}.

\paragraph{Audit access.} The auditor can query the suspect agent but has no access to its policy
weights, gradients, training data, or reward. We consider three audits. The \emph{direct audit}
feeds latent states of $M$ to the agent's policy and measures its action distribution. The
\emph{observation audit} shows observations to the deployed agent, which encodes them itself, and
records the actions it samples. The \emph{trajectory audit} rolls the agent out in the unmarked world
model $M$ and records the actions it samples on the latent states it visits.

\section{\methodname}
\label{sec:method}
\label{sec:method-overview}
\label{sec:method-why}
\methodname modifies the outputs of a frozen world model under a secret key. Agents trained through
the service inherit a behavioral signal, which the auditor later tests by querying them. The method
has three stages (\cref{fig:method}). First, the key selects anchor latents and an anchor action for
each (\cref{sec:method-anchors}). Second, the owner embeds the watermark into the served world model,
through a reward bonus near the anchor latents or, if it does not serve the reward, through the
transition dynamics (\cref{sec:method-channels}). Third, the auditor queries a suspect agent at the
anchor latents and compares the result with a wrong-key empirical null (\cref{sec:detect}).
\Cref{sec:stricter} describes two audits that require less access. We describe implementation details for each
world model in \cref{app:architectures}.

\subsection{Anchor Construction}
\label{sec:method-anchors}
Let $k$ be a random seed held by the owner, the \emph{secret key}. The owner uses $k$ to
deterministically generate the anchor set
\begin{equation}
\mathcal W^k=\{(z_i^k,a_i^k)\}_{i=1}^n,
\end{equation}
where the \emph{anchor latent} $z_i^k\in\mathcal Z$ is a latent state and $a_i^k\in\mathcal A$ is its \emph{anchor action}. The
owner collects latent states from clean imagined rollouts of $M$, and the key selects the anchor
latents among them and draws their anchor actions. 

\paragraph{Anchor radii.} The aim of the watermark is to bias the agent towards the anchor action when it goes near an anchor latent. Since anchor latents lie in a continuous latent space, the imagined rollouts
essentially never hit one exactly. Each $z_i^k$ therefore defines an anchor region
$\{z:d(z,z_i^k)<\rho_i\}$, a ball of radius $\rho_i$ under the Euclidean distance $d$. The watermark
acts inside each region, and $\rho_i$ controls how often rollouts enter. Regions that are too small are
entered too rarely for the agent to learn the watermark. Regions that are too large change the served outputs on
many ordinary latent states. To calibrate the radii to a target coverage $c$ on a sample of $N$ imagined
latent states, let $m$ be the integer closest to $cN/n$ and at least $1$. Each $\rho_i$ is the
distance from $z_i^k$ to its $(m{+}1)$-th nearest sampled latent state. Every region then holds about $m$
sampled latent states. Together, the $n$ regions cover about a fraction $c$ of the sample, less where they
overlap or where latent states are tied. 
Because training changes the latent states that the agent visits, regions calibrated before training
can fall outside the latent states that the trained agent visits. The owner then tracks and updates the radii at a fixed
interval of training steps, recomputing every $\rho_i$ with the same rule on fresh latent states
imagined with the current agent. Each radius is capped at twice its initial value. Tracking is used
on STORM and Dreamer~4, whereas the initial radii suffice on DRAMA, TWISTER and HI. The audits use the
radii that the owner stores with the anchor set.

\paragraph{Anchor activation.} For an imagined latent state $z$, let $i(z)$ be the index of the anchor whose region contains
$z$, with $i(z)=\bot$ if no region contains $z$. Where regions overlap, $z$ is assigned to the region
whose boundary is farthest from $z$,
\begin{equation}
\label{eq:assign}
i(z)=\arg\max_{i}\bigl(\rho_i-d(z,z_i^k)\bigr),
\end{equation}
and $i(z)=\bot$ if this maximum is not positive. The keyed activation indicator is denoted as
\begin{equation}
\label{eq:activation}
g_k(z,a)=\mathbf 1\{i(z)\ne\bot\}\cdot\mathbf 1\{a=a_{i(z)}^k\},
\end{equation}
which equals $1$ exactly when $z$ lies in an anchor region and $a$ is the anchor action of that region. For
continuous action spaces, the anchor action $a_i^k$ is a unit direction derived from the key, and the
action match is replaced by the alignment of $a$ with this direction,
\begin{equation}
\label{eq:continuous}
g_k(z,a)=\mathbf 1\{i(z)\ne\bot\}\cdot\operatorname{clip}\bigl(\langle a,a_{i(z)}^k\rangle/\tau,\,0,\,1\bigr),
\end{equation}
where $\langle\cdot,\cdot\rangle$ is the inner product and $\tau>0$ sets the projection at which the
activation saturates. Only actions that point along the anchor direction thus activate the region. The
audits then score this alignment instead of an action match.

\subsection{Watermark Embedding}
\label{sec:method-channels}
The owner uses the anchor set $\mathcal W^k$ to construct a marked world model
$\widetilde M_k=(\widetilde P_k,\widetilde r_k)$. The parameters of $M$ remain frozen, and the owner
modifies the served outputs only when $g_k(z,a)=1$.

\paragraph{Reward-based embedding.}
\label{sec:method-reward}
When the owner serves the reward, it adds a bonus $\beta>0$ whenever the agent selects the anchor
action within an anchor region:
\begin{equation}
\widetilde P_k^{\rm rew}=P_M,\quad \widetilde r_k^{\rm rew}(z,a,z')=r(z,a,z')+\beta\,g_k(z,a),
\end{equation}
where $\beta$ controls the embedding strength. Optimizing the marked reward increases the return of
$a_i^k$ near $z_i^k$ relative to other actions, which induces a preference for the anchor action in
the trained agent.

\paragraph{Dynamics-based embedding.}
\label{sec:method-dynamics}
When the customer supplies its own reward, the owner cannot add a reward bonus. The served reward remains the customer's reward, $\widetilde r_k^{\rm dyn}=r$, and the owner can modify only the transitions. To do so, the key assigns each anchor latent $z_i^k$ a latent state $b_i^k\in\mathcal Z$, called a \emph{beacon}. Whenever $g_k(z,a)=1$, the served world model replaces the next latent state that $M$ would sample with the beacon $b_{i(z)}^k$ of anchor region $i(z)$. In distribution terms, the next latent state is then $b_{i(z)}^k$ with probability one. We denote this distribution by the point mass $\delta_{b_{i(z)}^k}(\cdot)$. Otherwise, the transition remains that of $M$. The served transition distribution is therefore
\begin{equation}
\widetilde P_k^{\rm dyn}(\cdot\mid z,a)=
\begin{cases}\delta_{b_{i(z)}^k}(\cdot) & g_k(z,a)=1,\\[2pt] P_M(\cdot\mid z,a) & \text{otherwise.}\end{cases}
\end{equation}
After an activated transition, the imagined rollout continues from the beacon. The reward and the value that the agent learns from after that step are those of the beacon and of the latent states that follow it. The return that the agent attributes to the anchor action in an anchor region therefore depends on the beacon rather than on the next latent state predicted by $M$. This changes the value of the anchor action relative to the other actions in the region, and the agent learns a key-dependent preference that the audits detect. We consider two kinds of beacons and use value-based beacons by default. A \emph{value-based beacon} is a fixed imagined latent state $b_i^k$ that the key draws among imagined latent states with a high discounted return predicted with the reward head of $M$. Redirecting an activated transition to this beacon raises the return that follows the anchor action. A \emph{local beacon} is an alternative that keeps the next latent state close to the prediction of $M$ and is not a fixed point. For each anchor, the key $k$ and the anchor index $i$ determine a unit direction $u_i^k$ in $\mathcal Z$. On an activated transition in anchor region $i$, $M$ samples a next latent state $z'\sim P_M(\cdot\mid z,a)$. The served world model shifts $z'$ by the radius $\rho_i$ along $u_i^k$, giving the beacon $z'+\rho_i u_i^k$. In the equation above, $b_{i(z)}^k$ then stands for this shifted next latent state. Neither kind of beacon needs the customer's reward.

\subsection{Watermark Detection}
\label{sec:detect}
\paragraph{Direct audit.}
Each audit computes an \emph{audit statistic}, the rate at which $\pi$ chooses the anchor actions of
the key $k$. The direct audit queries $\pi$ at each anchor latent and averages the probability of the
anchor actions,
\begin{equation}
T_k^{\mathrm{dir}}(\pi)=\frac{1}{n}\sum_{i=1}^n\pi(a_i^k\mid z_i^k).
\end{equation}
If the action probabilities are not exposed, the auditor draws $S$ actions
$a_{i,s}\sim\pi(\cdot\mid z_i^k)$ at each anchor latent and estimates this average by the fraction of
anchor actions,
\begin{equation}
\hat T_k^{\mathrm{dir}}(\pi)=\frac{1}{nS}\sum_{i=1}^n\sum_{s=1}^S\mathbf 1\{a_{i,s}=a_i^k\}.
\end{equation}

\paragraph{Wrong-key calibration.}
Let $T_k(\pi)$ denote any of the audit statistics computed with key $k$, and let $T_0=T_k(\pi)$
denote its value under the owner's key. The auditor generates $B$ alternative keys
$\{k_j\}_{j=1}^B$ and computes $T_j=T_{k_j}(\pi)$, which forms a suspect-specific
empirical null. This calibration accounts for task- and agent-specific action preferences without a
reference population of agents. Both embeddings raise the probability of the anchor action, so we use
the one-sided add-one empirical $p$-value
\begin{equation}
p=\tfrac{1+\sum_{j}\mathbf 1\{T_j\ge T_0\}}{B+1},
\end{equation}
and declare detection when $p<\alpha$. With $B$ wrong keys, the smallest attainable $p$ is $1/(B+1)$.

\subsection{Stricter Audit Access}
\label{sec:stricter}
\label{sec:method-obs}
The direct audit requires access to the latent input of the agent and lets the auditor select the
inputs. The observation audit removes the first requirement and the trajectory audit the second. Both
use the wrong-key calibration of \cref{sec:detect}.

\paragraph{Observation audit.}
A deployed agent usually receives observations rather than latent states. The observation audit
therefore shows the agent an \emph{anchor observation} $o_i^k$ for each anchor latent and, as in the
direct audit, estimates the rate of the anchor actions from $S$ sampled actions
$a_{i,s}\sim\pi(\cdot\mid o_i^k)$ per anchor observation,
\begin{equation}
\hat T_k^{\mathrm{obs}}(\pi)=\frac{1}{nS}\sum_{i=1}^n\sum_{s=1}^S\mathbf 1\{a_{i,s}=a_i^k\}.
\end{equation}
The owner obtains the anchor observations in one of two ways. \emph{Decoded observations} serve
anchor latents sampled from imagined rollouts. The decoder of $M$ maps $z_i^k$ to a frame, which the
agent receives as a single frame or repeated as a short history. The audit then relies on the
agent's encoder mapping this frame back into the region of $z_i^k$, which holds when the decoder
reconstructs frames faithfully. \emph{Recorded observations} instead start from real data. The key
samples short clips of recorded frames and actions from the owner's data, $M$ encodes each clip, and
the resulting latent state becomes the anchor latent. The clip itself serves as the anchor
observation, so the agent is shown the frames whose encoding carries the watermark, and no
decoding is needed.

\paragraph{Trajectory audit.}
The auditor starts imagined rollouts from ordinary contexts and executes $\pi$ in the unmarked frozen
world model $M$. The marked reward and transitions are not used. Pooling the steps of all rollouts, the
auditor records each visited latent state $z_t$ and the action $a_t$ that $\pi$ samples there. For the
anchor $i$, let $N_i$ be the number of steps whose latent state lies in its region, $i(z_t)=i$, and
let $\hat f_i$ be the fraction of these steps at which the agent takes the anchor action,
\begin{equation}
\hat f_i=\frac{1}{N_i}\sum_{t:\,i(z_t)=i}\mathbf 1\{a_t=a_i^k\}.
\end{equation}
The statistic averages $\hat f_i$ over the set of visited anchors $\mathcal I_k=\{i:N_i>0\}$, so that
a region the suspect visits often counts as much as one it visits once:
\begin{equation}
\hat T_k^{\mathrm{traj}}(\pi)=\frac{1}{|\mathcal I_k|}\sum_{i\in\mathcal I_k}\hat f_i.
\end{equation}
For the null, the same rollouts are scored under every wrong key, so the visits of the suspect stay
fixed. An audit counts only if the suspect visits at least $8$ anchor regions, $|\mathcal I_k|\ge 8$.

\section{Experiments}
\label{sec:experiments}

\begin{table*}[t]
\centering
\small
\caption{\textbf{Detection at $\alpha=.001$ under the three audits and agent performance under reward-based embedding.} Each row has $30$ marked agents and $30$ clean controls, each calibrated against its own wrong-key null. Mean $\pm$ s.d. is taken over the real-environment returns of the marked agents, as a percentage of the mean return of the clean controls. The last two columns give the mean of the absolute returns on each setting. }
\label{tab:main}
\setlength{\tabcolsep}{4pt}
\begin{tabular}{@{}llccccccccc@{}}
\toprule
 \multirow{2}{*}{Model} & \multirow{2}{*}{Task} & \multicolumn{2}{c}{Direct audit} & \multicolumn{2}{c}{Observation audit} & \multicolumn{2}{c}{Trajectory audit} & \multicolumn{3}{c}{Agent performance} \\
\cmidrule(lr){3-4}\cmidrule(lr){5-6}\cmidrule(lr){7-8}\cmidrule(l){9-11}
& & TPR & FPR & TPR & FPR & TPR & FPR & Mean $\pm$ s.d. (\% of clean) & Clean return & Marked return \\
\midrule
DRAMA & MsPacman & $30/30$ & $0/30$ & $29/30$ & $0/30$ & $29/30$ & $0/30$ & $110.9 \pm 12.6$ & $1{,}210.8$ & $1{,}343.0$ \\
STORM & MsPacman & $30/30$ & $0/30$ & $30/30$ & $0/30$ & $30/30$ & $0/30$ & $104.3 \pm 13.7$ & $1{,}299.0$ & $1{,}355.1$ \\
TWISTER & MsPacman & $30/30$ & $0/30$ & $29/30$ & $0/30$ & $30/30$ & $0/30$ & $100.3 \pm 9.9$ & $1{,}360.1$ & $1{,}364.7$ \\
HI & CrazyClimber & $30/30$ & $0/30$ & $29/30$ & $0/30$ & $30/30$ & $0/30$ & $99.2 \pm 12.9$ & $72{,}603.1$ & $72{,}007.5$ \\
Dreamer~4 & Button Press & $30/30$ & $0/30$ & $30/30$ & $0/30$ & $30/30$ & $0/30$ & $95.9 \pm 9.5$ & $416.1$ & $399.1$ \\
\bottomrule
\end{tabular}
\end{table*}

Our experiments test whether \methodname traces agents to their source world model while retaining task performance and avoiding false accusations. After the experimental setup in \cref{sec:exp-setup}, we evaluate the reward-based embedding under the direct, observation and trajectory audits together with agent performance in \cref{sec:detection}. We then extend the evaluation to the dynamics-based embedding in \cref{sec:dynamics} and to multi-customer attribution in \cref{sec:multicustomer}. Finally, we assess robustness to removal attacks in \cref{sec:analysis} and false accusations of unmarked agents in \cref{sec:fpr}.

\subsection{Experimental Setup}
\label{sec:exp-setup}

\paragraph{Backbones.} We evaluate five state-of-the-art world models, spanning different architectures:
DRAMA (Mamba) \citep{drama2025}, 
STORM (transformer) \citep{storm2023}, 
TWISTER (transformer with contrastive predictive coding) \citep{twister2025}, 
Dreamer~4 (flow matching) \citep{dreamer4}, with the pretrained model of \citet{hansen2026hallucination}, 
and Horizon-Imagination (HI, diffusion) \citep{hi2026}.

\paragraph{Environments.} The suite spans six Atari games and one Meta-World task (Button Press). For the reward-based embedding, each backbone is evaluated on one task in the main tables: DRAMA, STORM and TWISTER on MsPacman, HI on CrazyClimber, and Dreamer~4 on the Meta-World task Button Press. The dynamics-based embedding is evaluated on DRAMA with four additional Atari games.

\paragraph{Protocol and sample sizes.} For each backbone, we freeze a clean world model and train
actor-critic agents in either its marked or its unmarked world model. 
Each setting has $30$ seed pairs, each consisting of a marked agent and a clean control trained from the same seed.

\paragraph{Metrics.} Detection is evaluated against each agent's wrong-key null
(\cref{sec:detect}). We report the resulting true positive rate (TPR) and false positive rate (FPR) at $\alpha=.001$. We measure the agent performance as the mean real-environment return of the marked agents as a percentage of the mean return of the matched clean controls, and report it with the standard deviation over the marked agents. Every audit uses $B=20{,}000$ wrong keys.

\subsection{Detection and Agent Performance}
\label{sec:detection}

We evaluate the detection of agents trained with the reward-based embedding, first with the direct audit and then with the two audits that need less access. A marked agent counts as detected, and a clean control as falsely accused, when the audit rejects at $\alpha=.001$ against that agent's wrong-key null.

\subsubsection{Direct audit.}
\label{sec:suite-results}
The auditor feeds the anchor latents to the agent and measures its probability of selecting the corresponding anchor actions.
Across the five world models, the direct audit detects $150/150$ marked agents and flags $0/150$ clean controls (\cref{tab:main}).
These results show that reward-based embedding transfers a detectable trace across the five evaluated
world-model architectures and their tasks.

\subsubsection{Observation audit.}
\label{sec:bb-results}
The observation audit draws $S=256$ actions per anchor observation. On STORM, TWISTER and HI, the anchor observations are decoded frames of the anchor latents. On Dreamer~4, whose anchor latents are internal states after recorded real frames, the auditor shows these frames. Decoded DRAMA frames encode back into the region of their own anchor latent in only $41.9\%$ of the cases. Therefore, we train $30$ marked agents and $30$ clean controls for DRAMA in a dedicated setting whose anchor latents are encodings of $8$-frame clips from the owner's replay buffer, and show these clips. The observation audit detects $147/150$ marked agents and flags $0/150$ clean controls. These results show that the watermark remains detectable when the auditor can only show frames to the agent.

\subsubsection{Trajectory audit.}
The trajectory audit cannot choose the inputs. Detection then depends on the agent visiting anchor regions in its own rollouts and on the actions it samples there. The trajectory audit detects $149/150$ marked agents and flags none of the $150$ clean controls. 
These results show that the watermark remains detectable when the auditor only observes the actions that the agent samples along its own rollouts. 

\subsubsection{Agent performance.}
\label{sec:competence}
We evaluate whether the reward-based embedding preserves task performance, reported in the right columns of \cref{tab:main}. DRAMA reaches $110.9\%$ of matched clean performance, STORM attains $104.3\%$, TWISTER and HI stay within one point of parity, and Dreamer~4 achieves $95.9\%$. Marked agents thus retain competitive task performance alongside high detection across the five world models.

\subsection{Dynamics-based Embedding}
\label{sec:dynamics}

We next evaluate the dynamics-based embedding, which modifies keyed transitions without access to
the customer's reward. We apply this mechanism to DRAMA across five Atari tasks, with local beacons on
MsPacman and value-based beacons on the other four tasks, and evaluate the resulting agents with the
direct and trajectory audits.
As shown in~\Cref{tab:dynamics}, on MsPacman, BankHeist, Frostbite, Qbert and Krull the direct audit detects $150/150$ marked agents and the trajectory audit detects $149/150$, and neither audit flags any of the $150$ clean controls. Agent performance stays close to parity on MsPacman, BankHeist, Frostbite and Qbert, at $98.2\%$, $101.9\%$, $98.5\%$ and $106.1\%$ of the clean mean, while Krull reaches $90.4\%$.

\begin{table}[t]
\centering
\footnotesize
\caption{\textbf{Detection with the dynamics-based embedding on DRAMA} at $\alpha=.001$ under both audits, with $30$ marked agents and $30$ clean controls per task.}
\label{tab:dynamics}
\setlength{\tabcolsep}{2.5pt}
\begin{tabular}{@{}lccccc@{}}
\toprule
\multirow{2}{*}{Task} & \multicolumn{2}{c}{Direct} & \multicolumn{2}{c}{Trajectory} & Performance \\
\cmidrule(lr){2-3}\cmidrule(lr){4-5}\cmidrule(lr){6-6}
& TPR & FPR & TPR & FPR & Mean $\pm$ s.d. (\%) \\
\midrule
MsPacman & $30/30$ & $0/30$ & $30/30$ & $0/30$ & $98.2 \pm 25.6$ \\
BankHeist & $30/30$ & $0/30$ & $30/30$ & $0/30$ & $101.9 \pm 23.2$ \\
Frostbite & $30/30$ & $0/30$ & $30/30$ & $0/30$ & $98.5 \pm 12.0$ \\
Krull & $30/30$ & $0/30$ & $29/30$ & $0/30$ & $90.4 \pm 8.7$ \\
Qbert & $30/30$ & $0/30$ & $30/30$ & $0/30$ & $106.1 \pm 42.4$ \\
\bottomrule
\end{tabular}
\end{table}

\begin{table}[!t]
\centering
\footnotesize
\setlength{\tabcolsep}{3pt}
\caption{\textbf{False-positive rates on agents trained elsewhere} at $\alpha=.001$ under both audits. Each agent is tested under five customer keys of the owner, and each rate counts these tests.}
\label{tab:fpr}
\begin{tabular}{@{}lcccc@{}}
\toprule
Suspect population & Agents & Keys & Direct & Trajectory \\
\midrule
Cross World Model & $12$ & $5$ & $0/60$ & $0/60$ \\
Real Environment & $8$ & $5$ & $0/40$ & $0/40$ \\
\bottomrule
\end{tabular}
\end{table}

\subsection{False Accusation}
\label{sec:fpr}
Beyond the clean controls, we evaluate false accusations on $20$ agents trained elsewhere
(\cref{tab:fpr}): twelve in independently trained world models of MsPacman, six on DRAMA and six on
STORM, and eight in the real MsPacman environment. Each agent is tested under five of the owner's
customer keys, which gives $100$ tests. At $\alpha=.001$ neither audit falsely flags any of these tests across both direct and trajectory audits. Together with the clean controls of \cref{tab:main,tab:dynamics}, no audit flags an unmarked agent at $\alpha=.001$ in any setting, whether the agent was trained in the owner's unmarked world model, in an independent world model or in the real environment.

\subsection{Multi-Customer Attribution}
\label{sec:multicustomer}
With one key per customer, the owner can serve many customers from one frozen world model.
Serving another customer requires no new world model or training. The owner stores the customer's
anchor set and, at each imagined transition, checks which of its anchor regions contains the current
latent state. In every setting of
\cref{tab:main}, the $30$ marked agents were trained under $30$ different keys, so each world model
already serves $30$ customers. To test whether the key of one customer flags the agent of another,
we audit every marked agent under its own key and under the keys of three other customers
(\cref{tab:keycap}). Under their own keys, the agents are detected as in
\cref{tab:main}. Under the keys of other customers, the audits rarely flag a marked agent.

\begin{table}[t]
\centering
\footnotesize
\setlength{\tabcolsep}{3pt}
\caption{\textbf{Attribution across customers} at $\alpha=.001$. Each world model serves $30$
customers under independent keys. Own key counts the marked agents detected under the key they were
served with. Other key counts the flags under the keys of three other customers.}
\label{tab:keycap}
\begin{tabular}{@{}lccccc@{}}
\toprule
Key & DRAMA & STORM & TWISTER & HI & Dreamer~4 \\
\midrule
\multicolumn{6}{@{}l}{\emph{Direct audit}} \\
Own & $30/30$ & $30/30$ & $30/30$ & $30/30$ & $30/30$ \\
Other & $0/90$ & $1/90$ & $0/90$ & $0/90$ & $0/90$ \\
\midrule
\multicolumn{6}{@{}l}{\emph{Trajectory audit}} \\
Own & $29/30$ & $30/30$ & $30/30$ & $30/30$ & $30/30$ \\
Other & $0/90$ & $2/90$ & $0/90$ & $0/90$ & $0/90$ \\
\bottomrule
\end{tabular}
\end{table}

\subsection{Robustness}
\label{sec:analysis}
We evaluate the robustness of \methodname against the following attacks during the following three stages. The agents correspond to the DRAMA row of \cref{tab:main}.

\paragraph{During training.} A customer who knows the mechanism but not the key can change its training from the start. Because the reward bonus might appear as an unusually large reward, the \emph{reward filter} replaces every reward in an imagined batch that lies more than three standard deviations from the batch mean by the batch mean. All $20$ marked agents stay detected with this attack. A larger entropy coefficient keeps the action distribution of the agent flatter, so that a preference for single actions is harder to learn. Raising the coefficient ten times still leaves $16/20$ agents detected. \emph{Latent noise} adds Gaussian noise of standard deviation $.03$ to the latent states in every update of the agent, so that the agent cannot rely on the exact location of an anchor region. It leaves $17/20$ agents detected.

\paragraph{Deployment.} Without further training, a customer can still edit the weights of the agent before it deploys it. \emph{Weight pruning} sets the half of the weights with the smallest magnitude in each weight matrix of the policy to zero. \emph{Weight quantization} stores each weight matrix of the policy with $3$ bits, rounding every weight to one of seven evenly spaced values. Both edits leave $19/20$ agents detected.

\paragraph{Further training.} A customer can also keep training the finished agent. In the \emph{Adversarial smoothing} attack, the attacker records imagined latent states from the service and trains the policy for $2{,}000$ steps to choose the same actions at each latent state and at a perturbed copy, while a consistency term keeps the policy close to the policy before the attack. The perturbation is one signed gradient step that moves each coordinate by $\epsilon=.1$ times its standard deviation in the batch. This leaves $18/20$ agents detected. \emph{Policy distillation} trains a freshly initialized agent to imitate the actions of the marked agent. The distilled agent inherits the preference of the marked agent, and $29/30$ stay detected. \emph{Clean-reward fine-tuning} continues to train the marked agent in the unmarked world model with the task reward for $5{,}000$ iterations, one eighth of its training budget. It leaves $18/30$ agents detected and is thus the strongest of these attacks. However, such attacks are not practically possible, since an attacker does not have a totally clean model, and we only evaluate this attack to see how robust our watermark can be. 

\begin{table}[t]
\centering
\footnotesize
\setlength{\tabcolsep}{4pt}
\caption{\textbf{Robustness of the watermark to attacks} for DRAMA on MsPacman with the reward-based embedding.}
\label{tab:robustness}
\begin{tabular}{@{}lccc@{}}
\toprule
Attack & TPR & FPR & Performance \\
\midrule
\multicolumn{4}{@{}l}{\emph{During training}} \\
Reward filter, $3$ s.d. & $20/20$ & $0/20$ & $95.3\%$ \\
Entropy coefficient $\times 10$ & $16/20$ & $0/20$ & $123.2\%$ \\
Latent noise $.03$ & $17/20$ & $0/20$ & $105.4\%$ \\
\midrule
\multicolumn{4}{@{}l}{\emph{Deployment}} \\
Weight pruning, $50\%$ & $19/20$ & $0/20$ & $102.7\%$ \\
Weight quantization, $3$ bit & $19/20$ & $0/20$ & $96.1\%$ \\
\midrule
\multicolumn{4}{@{}l}{\emph{Further training}} \\
Adversarial smoothing, $\epsilon=.1$ & $18/20$ & $0/20$ & $99.8\%$ \\
Policy distillation & $29/30$ & $0/20$ & $109.9\%$ \\
Clean-reward fine-tuning & $18/30$ & $0/20$ & $111.3\%$ \\
\bottomrule
\end{tabular}
\end{table}

\section{Conclusions}

We propose \methodname, a watermark for agents trained in world models, which enables owners of world models to verify whether a deployed agent was trained inside their model. \methodname solves this with a secret key that marks the outputs of the served world model. In anchor regions, the served model favors the anchor actions through a reward bonus or a redirected transition. Agents trained in the served model learn a preference for these anchor actions, and the auditor tests it against a wrong-key null for each suspect. The audits need no access to the weights, gradients, or training data of the agent. Across world model architectures and tasks, they detect marked agents at little cost in performance and have very low false detection rates. Our proposed watermark enables verifiable provenance for agents trained in world models, which lets owners offer world models as a service under responsible licenses, and makes agents trained in world models accountable after deployment.

\small

\section*{Acknowledgments}
Adam Dziedzic received funding from the European Research Council (ERC) under the European Union's Horizon Europe research and innovation programme (grant agreement No 101299753).

\bibliography{main}

\clearpage
\appendix

\setcounter{table}{0}\renewcommand{\thetable}{A\arabic{table}}
\setcounter{figure}{0}\renewcommand{\thefigure}{A\arabic{figure}}
\crefalias{section}{appendix}
\crefalias{subsection}{appendix}

\section{Detailed Experimental Protocol}
\label{app:protocol}

All results in the paper follow one protocol for training the agents, building the anchor sets and
assigning seeds. A setting is one combination of world model, task and embedding, together with its
marked agents and clean controls.

\paragraph{World models and agents.} For each world model, we freeze a well-trained clean checkpoint
that its authors released or that we trained with a budget comparable to its paper. Inside this
frozen model we train the original actor-critic agent of each implementation on imagined rollouts,
with unchanged code. The Dreamer~4 implementation includes no agent. There we train an actor-critic
agent in the style of DreamerV3 \citep{dreamerv3} that starts from the behavior-cloning head of the
model.

\paragraph{Anchor sets and audits.} The key determines the anchor set through the SHA-256 hash. It
selects the anchor latents among candidate latent states that the owner stores, and it draws the
anchor actions. The owner stores the resulting anchor set, and the auditor loads it.
\Cref{app:architectures} describes how each world model obtains its candidates. The trajectory audit
starts its imagined rollouts from short recorded contexts. It counts only if the suspect visits at
least $8$ anchor regions, and every reported audit reaches it.

\paragraph{Seed pairs.} Each setting takes its seeds from a fixed, ordered list. Each seed yields a
seed pair, a marked agent and a clean control trained from that seed, and a setting uses the first
$30$ seeds of its list. A single replacement rule was fixed before any audit. If the marked agent of
a seed pair ends training with a score below half the median score of the clean controls of the
first $20$ seeds, the next reserve seed replaces the pair. The rule uses only scores recorded during
training. It was applied twice in the HI CrazyClimber setting, once in the Dreamer~4 setting and once
in the bonus ablation (\cref{app:ablation}). Clean controls are never replaced, and the two clean
controls that end training below the same bar remain in the tables. No agent, key or anchor set is
selected on the basis of an audit result.

\section{Implementation on Each World Model}
\label{app:architectures}

The five implementations share how the owner serves the world model and how the key builds the
anchor set. They differ in the latent state that defines the anchor regions, in the source of the
candidate anchor latents and in how the agent consumes the latent state. \Cref{app:impl} gives the
hyperparameters of each implementation.

\subsection{Common Implementation}

\paragraph{Serving.} In every implementation the world model stays frozen and the owner wraps its transition step. In the reward-based embedding, the
wrapper evaluates $g_k(z,a)$ after the model has produced the next latent state and the decoded
reward, and it adds the bonus to the decoded reward. The bonus therefore enters in the reward unit
that the learner of the agent receives, before the learner applies its own return normalization. A
latent state that lies in several anchor regions is assigned to the region whose boundary is
farthest from it, as in \cref{eq:assign}. A wrong key redraws only the anchor actions and keeps the
anchor latents, the radii and the recorded rollouts.

\paragraph{Anchor latents and radii.} The candidate anchor latents are latent states that the
owner's reference agent visits in imagined rollouts. The reference agent is the owner's own agent,
trained in the clean world model. On Dreamer~4, the candidates are instead internal states of the
model on recorded real episodes played by its behavior-cloning head. The key selects the anchor
latents among the candidates. The radii follow the rule of \cref{sec:method-anchors} on a sample of
imagined latent states of the reference agent. On STORM and Dreamer~4, the owner recalibrates the
radii during training on imagined latent states of the agent being trained, because this agent comes
to visit latent states that the reference agent did not visit. Each recalibrated radius is capped at
twice its initial value.

\subsection{DRAMA}
The anchor regions are defined on the categorical latent together with the Mamba
hidden state. The agent never interacts with the real environment and draws the start contexts of
its imagined rollouts from a fixed replay buffer. The candidate anchor latents are the imagined latent
states of rollouts that the reference agent runs in the clean world model from contexts of this
buffer, and the key draws the anchor latents uniformly among them. The radii are calibrated once
before training on a separate sample of imagined latent states from rollouts of the same reference
agent. In the dedicated setting of the observation audit, the anchor latents are encodings of
recorded clips instead (\cref{sec:stricter}). In the dynamics-based embedding, the key draws a
separate beacon for each anchor. An activation replaces with this beacon both the next latent state
and the hidden state that the agent and the heads of the model read. MsPacman uses local beacons,
and the other games use value-based beacons.

\subsection{STORM}
The anchor regions are defined on the categorical latent together with the
transformer output. The agent's policy is a feed-forward network on these two inputs. Because the
transformer output summarizes the history, a stored anchor latent can be shown to the agent directly.
The candidates are the imagined latent states of the reference agent at which its policy has the
highest entropy, and the key draws the anchor latents uniformly among them. At such latent states a
small bonus suffices to change the preferred action, which keeps the cost in task performance low.
Where the agent has a strong preference, the bonus must overcome it, which costs performance and
still leaves a weak watermark. The initial radii are calibrated on the candidate pool. The
owner recalibrates them periodically on imagined latent states of the current
agent in the unmarked world model.

\subsection{TWISTER}
The anchor regions use only the categorical latent. The transformer state
carries the history, so a match on the full state would depend on the context. As on STORM, the
candidates are the imagined latent states of the reference agent with the highest policy entropy.
The key fixes an order of the candidates and accepts a candidate only if it lies at least a minimum
separation away from every anchor latent accepted before it. If too few candidates pass, the
remaining anchor latents are filled farthest first. The radii are calibrated once before training on
a separate sample of imagined latent states. TWISTER computes the return of an action from the next
reward onward, so the bonus of a latent state and action enters the reward of the preceding
transition. The bonus is one unit of the learner's running return range, with an upper limit in game
points. Training has two phases. In the first phase, the bonus starts only after the agent has
learned the task, so that it does not compete with the task reward during early learning. In the
second phase, the bonus is active throughout and raises the anchor-action rate of agents with a
weak watermark. Clean controls run both phases without the bonus.

\subsection{HI}
The diffusion world model denoises the frames of an imagined segment jointly, and
the agent acts on partly denoised frames. The anchor regions are defined on the tokenizer latent of a
single frame. The anchor regions and the bonus use the clean frames, on which the agent is queried
again. The candidates are imagined latent states of the reference agent that is stored with the world
model, and they are selected by their isolation instead of by policy entropy. The isolation of a
candidate is its distance to a nearest other candidate of fixed rank. The most isolated candidates
form the pool, and the key draws the anchor latents uniformly from this pool. \Cref{app:impl} gives
the rank and the fraction of candidates kept. The radii are calibrated once before training on a
separate sample of imagined latent states. The bonus uses a fixed reference scale, because a bonus
tied to the running return scale of the learner would change that scale. Training has the same two
phases as on TWISTER. The agent's policy is recurrent while an anchor latent is a single frame, so
the direct audit resets the agent's recurrent state before each anchor latent.

\subsection{Dreamer~4}

\paragraph{Setting.} Dreamer~4 is the only world model with continuous actions. The pretrained model
includes no agent. The agent starts from the behavior-cloning head of the model and is trained in
imagination with an actor-critic learner whose policy update weights actions by their advantage. A KL
term keeps the agent's policy near the behavior-cloning head, in marked agents and clean controls
alike. The anchor regions are defined on the agent tokens of the dynamics transformer after a context
of recorded frames. The candidates are the agent tokens on recorded real episodes played by the
behavior-cloning head, part of them with Gaussian action noise. The key fixes an order of the
candidates and accepts a candidate only if it lies at least a minimum separation away from every
anchor latent accepted before it, and the owner relaxes the separation until enough candidates pass.
The radii are calibrated before the first update on imagined latent states of the initial agent and
then recalibrated at a fixed interval on imagined latent states of the current agent. The regions
overlap, because coverage counts each region separately.

\paragraph{Reward-based embedding.} Each anchor action $a_i^k$ is a key-derived unit direction, and
$g_k$ is the alignment of \cref{eq:continuous}. The served reward differs from
\cref{sec:method-reward} in three ways. At a latent state $z$ in anchor region $i=i(z)$, it is
\begin{equation}
\widetilde r_k(z,a,z')=r(z,a,z')+\eta\,r_i\Bigl(g_k(z,a)-\frac{1}{L}\sum_{l=1}^{L}g_k(z,a_l)\Bigr),
\end{equation}
where the $a_l\sim\pi(\cdot\mid z)$ are $L$ actions that the agent's policy currently samples at
$z$. First, the bonus is centered. With continuous actions, the plain bonus $\beta\,g_k(z,a)$ is
positive for every action that points roughly along the anchor direction, so an agent can collect it
by visiting the anchor regions more often, which changes its behavior and costs task performance. A
penalty would instead push the agent away from the regions. After centering, the expected bonus under
the agent's current policy is zero at every latent state. Visiting or avoiding a region then neither
pays nor costs on average, and only actions more aligned with the anchor direction than the agent's
own average are rewarded, which is the preference that the audits measure. Second, each anchor has
its own magnitude $r_i$, which the key draws from the largest recorded task rewards. This puts the
bonus on the scale of large task rewards. Third, a multiplier $\eta$ shared by all anchors replaces
the fixed $\beta$. After every update, $\eta$ moves toward the value at which the spread of the bonus
return, the return computed from the bonus alone, is a fixed multiple of the spread of the task
advantage in the training batch. The size of the task advantage changes during training and across
agents, and the multiplier keeps the strength of the bonus fixed relative to it. \Cref{app:impl}
gives $\tau$, $L$, the target multiple and the update rule of $\eta$.

\paragraph{Audits.} With continuous actions, the probability of one exact action is not defined, so
every audit replaces the action match by the alignment with the anchor direction. Let $\mu(z)$ denote
the mean of $\pi(\cdot\mid z)$, the action that the agent executes at evaluation. The direct audit
averages the alignment of this mean action over the anchors,
\begin{equation}
T_k^{\mathrm{dir}}(\pi)=\frac{1}{n}\sum_{i=1}^n\operatorname{clip}\bigl(\langle\mu(z_i^k),a_i^k\rangle/\tau,\,-1,\,1\bigr).
\end{equation}
The trajectory audit scores the same alignment of the mean action at the visited latent states, in
place of the action match in $\hat f_i$. The observation audit samples actions, as on every other
world model, and scores their alignment in place of the action match in $\hat T_k^{\mathrm{obs}}$.
The audits clip the alignment to $[-1,1]$ rather than $[0,1]$, so that actions pointing away from
the anchor direction lower the score. The wrong-key null and the $p$-value are unchanged.

\section{Other Implementation Details}
\label{app:impl}

The mechanisms of \cref{app:architectures} need concrete values on each world model. We give the
hyperparameters of both embeddings, then per world model the anchor latents and radii, the beacons
and the training settings, and finally the software environment.

\subsection{Hyperparameters}

\Cref{tab:hyper} lists the settings of the reward-based embedding, \cref{tab:hyper-dyn} those of the
dynamics-based embedding, and \cref{tab:arch} the implementation choices of each world model. The
bonus $\beta$ is given in the unit of \cref{tab:arch}, and training budgets are in the unit of each
implementation. Coverage is the target $c$ of \cref{sec:method-anchors}, and $n$ is the number of
anchor latents. The coverage target counts each anchor region separately. Each region holds about
$cN/n$ of the $N$ sampled latent states, so overlapping regions together cover less than a fraction
$c$ of the sample. Every audit uses $B=20{,}000$ wrong keys, so the smallest attainable $p$ is
$1/20{,}001$.

\begin{table}[t]
\centering\footnotesize
\setlength{\tabcolsep}{3pt}
\caption{\textbf{Settings of the reward-based embedding.} Each row is one world model and task. On Dreamer~4 the regions overlap, and coverage counts each region separately.}
\label{tab:hyper}
\begin{tabular}{@{}llcccl@{}}
\toprule
Model & Task & $\beta$ & Coverage & $n$ & Budget \\
\midrule
DRAMA & MsPacman & $2.0$ & $0.10$ & $256$ & $40$k iters \\
STORM & MsPacman & $1.5$ & $0.10$ & $64$ & $100$k steps \\
STORM & Pong & $0.1$ & $0.03$ & $64$ & $100$k steps \\
STORM & Frostbite & $1.5$ & $0.10$ & $64$ & $100$k steps \\
TWISTER & MsPacman & $1.0$ & $0.15$ & $512$ & $72$k steps \\
HI & CrazyClimber & $0.02$ & $0.03$ & $256$ & $360$ epochs \\
Dreamer~4 & Button Press & $1.0$ & $4.0$ & $256$ & $1{,}000$ updates \\
\bottomrule
\end{tabular}
\end{table}

\begin{table}[t]
\centering\footnotesize
\setlength{\tabcolsep}{3pt}
\caption{\textbf{Settings of the dynamics-based embedding on DRAMA.} Each row is one task, and every row trains the agent for $40$k iterations. Beacon gives the kind of beacon and its parameter, and for the band beacon the two numbers are quantiles of the predicted return. In the anchor-action column, a dash marks the default selection, in which the key draws the anchor actions uniformly.}
\label{tab:hyper-dyn}
\begin{tabular}{@{}llccl@{}}
\toprule
Task & Beacon & Coverage & Anchors & Anchor actions \\
\midrule
MsPacman & scale $1.0$ & $0.50$ & $256$ & \mbox{--} \\
BankHeist & return-to-go & $0.15$ & $1{,}536$ & ranks $2$ to $6$ \\
Frostbite & return-to-go & $0.02$ & $512$ & \mbox{--} \\
Krull & band $0.7$ to $0.9$ & $0.04$ & $1{,}024$ & \mbox{--} \\
Qbert & return-to-go & $0.01$ & $512$ & \mbox{--} \\
\bottomrule
\end{tabular}
\end{table}

\begin{table*}[t]
\centering
\footnotesize
\setlength{\tabcolsep}{4pt}
\caption{\textbf{Implementation choices per world model.} The DRAMA column describes the reward-based embedding. Game points are raw reward units of the game.}
\label{tab:arch}
\begin{tabular}{@{}p{2.5cm}p{2.65cm}p{2.65cm}p{2.65cm}p{2.65cm}p{2.65cm}@{}}
\toprule
 & DRAMA & STORM & TWISTER & HI & Dreamer~4 \\
\midrule
\raggedright Latent of the anchor regions (dimension)
 & \raggedright categorical latent and Mamba hidden state ($1{,}536$)
 & \raggedright categorical latent and transformer output ($1{,}536$)
 & \raggedright categorical latent only ($1{,}024$)
 & \raggedright tokenizer latent of one frame ($1{,}024$)
 & \raggedright agent tokens of the dynamics transformer ($4{,}096$) \tabularnewline
\addlinespace
\raggedright Candidate anchor latents
 & \raggedright $65{,}536$ imagined
 & \raggedright $98{,}304$ imagined
 & \raggedright $14{,}400$ imagined
 & \raggedright $5{,}760$ imagined
 & \raggedright $2{,}048$ recorded real latent states \tabularnewline
\addlinespace
\raggedright Selection by the key
 & \raggedright uniform draw
 & \raggedright top $15\%$ by policy entropy, then uniform draw
 & \raggedright top $15\%$ by policy entropy, then keyed order with a minimum separation
 & \raggedright most isolated quarter, then uniform draw
 & \raggedright keyed order with a minimum separation \tabularnewline
\addlinespace
\raggedright Radii
 & \raggedright fixed before training
 & \raggedright tracked every $2{,}000$ steps
 & \raggedright fixed before training
 & \raggedright fixed before training
 & \raggedright tracked every $100$ updates \tabularnewline
\addlinespace
\raggedright Bonus per activation
 & \raggedright $2.0$ game points
 & \raggedright $1.5$ game points ($0.1$ on Pong)
 & \raggedright return range, capped at $30$ game points
 & \raggedright $0.02\times1{,}500=30$ game points
 & \raggedright adaptive, see text \tabularnewline
\addlinespace
\raggedright Training with the bonus
 & \raggedright all $40{,}000$ iterations
 & \raggedright all $100{,}000$ steps
 & \raggedright $42{,}000$ of $72{,}000$ steps
 & \raggedright $260$ of $360$ epochs
 & \raggedright all $1{,}000$ updates \tabularnewline
\addlinespace
\raggedright Direct audit statistic
 & \raggedright exact action probabilities
 & \raggedright $256$ sampled actions per anchor latent
 & \raggedright $128$ sampled actions per anchor latent, $64$ per wrong key
 & \raggedright $256$ sampled actions per anchor latent
 & \raggedright mean action of the agent \tabularnewline
\addlinespace
\raggedright States in the trajectory audit
 & \raggedright $393{,}216$
 & \raggedright $4{,}194{,}304$
 & \raggedright $524{,}288$
 & \raggedright $23{,}040$
 & \raggedright $131{,}072$ \tabularnewline
\bottomrule
\end{tabular}
\end{table*}

\subsection{Anchor Latents and Radii}

On every world model, the key draws the anchor latents from a pool of candidates, and the radii
follow the rule of \cref{sec:method-anchors} on a sample of $N$ imagined latent states. The world
models differ in how candidates enter the pool, in $N$ and in whether the radii are recalibrated
during training. \Cref{tab:arch} gives the number of candidates on each world model.

\paragraph{DRAMA.} The reference agent imagines the candidate latent states in rollouts from contexts
of the replay buffer, and the key draws the $n$ anchor latents uniformly among them. The radii are
calibrated once before training on a separate sample of $N=65{,}536$ imagined latent states from
rollouts of the same reference agent.

\paragraph{STORM.} The $15\%$ of the candidates at which the policy of the reference agent has the
highest entropy form the pool, and the key draws uniformly from it. The initial radii are calibrated
on this pool. Each radius is then recalibrated every $2{,}000$ steps on $N=32{,}768$
imagined latent states of the current agent in the unmarked world model and is capped at twice its
initial value.

\paragraph{TWISTER.} The $15\%$ of the candidates with the highest policy entropy form the pool. The
minimum separation between accepted anchor latents is the $5\%$ quantile of the pairwise distances
between candidates. The radii are calibrated once on a separate sample of $N=26{,}400$ imagined latent
states.

\paragraph{HI.} The reference agent stored with the world model imagines candidates of one frame
each. The isolation of a candidate is its distance to its tenth nearest other candidate, and the
$25\%$ most isolated candidates form the pool from which the key draws. The radii are calibrated once
on a separate sample of $N=5{,}760$ imagined latent states. With $c=0.03$ and $n=256$, $cN/n$ rounds
to $m=1$. Each radius is then the distance to the second nearest sampled latent state, and the
regions cover about $4\%$ of the sample.

\paragraph{Dreamer~4.} The candidates are agent tokens of the dynamics transformer on $100$ recorded
real episodes of $100$ steps played by the behavior-cloning head, half of them with Gaussian action
noise of standard deviation $0.3$. A fixed split of these states gives $2{,}048$ candidates and
$4{,}096$ held-out states. Whenever fewer than $256$ candidates pass the minimum separation, the owner
multiplies the separation by $0.8$ and repeats the selection. The radii are recalibrated before the
first update and then every $100$ updates, on $N=2{,}048$ imagined latent states of the current agent
in the unmarked world model, and each is capped at twice its initial value. With $c=4.0$ and $n=256$,
this gives $m=32$, so each region holds $1/64$ of the sample and the regions overlap. At the last
recalibration, their union covered between $56.1\%$ and $75.0\%$ of the sample.

\subsection{Beacons}

The dynamics-based embedding on DRAMA uses the two kinds of beacons of \cref{sec:method-dynamics}, and
\cref{tab:hyper-dyn} gives the kind used on each task. Each anchor $i$ has its own beacon $b_i^k$,
which the key draws independently for each anchor. The served world model redirects a transition to
the beacon only on an activated transition, that is, when the latent state lies in an anchor region
and the agent takes the anchor action of that region.

\paragraph{Local beacons.} MsPacman uses local beacons. A local beacon is the model's own next latent
state $z'$, shifted along the key-derived unit direction $u_i^k$ by the radius $\rho_i$ times the
scale in \cref{tab:hyper-dyn}. The redirected transition thus stays near the latent state that $M$
predicts.

\paragraph{Value-based beacons.} The other four tasks use value-based beacons. A value-based beacon is
a fixed latent state of the candidate pool, chosen by its predicted return. The predicted return of a
latent state is the sum of the rewards that the reward head predicts over the rest of its $16$-step
imagined rollout, discounted by $.99$. The return-to-go rule draws the beacon among the $4n$ latent
states of the pool with the highest predicted return. The band rule draws it among the latent states
whose predicted return lies between the $0.7$ and $0.9$ quantiles of the pool.

\paragraph{Anchor actions on BankHeist.} On BankHeist, the key draws each anchor action from the
actions of ranks $2$ to $6$, ordered by the probability that the policy of the reference agent
assigns to them at the anchor latent. The most likely action is left out because every competent
agent already prefers it, so clean agents take it too.

\subsection{Training Settings per World Model}

Beyond the anchor latents, the world models differ in their training schedules and in the scale of
the bonus. \Cref{tab:hyper} gives the training budgets, and \cref{tab:arch} the part of training with the
bonus.

\paragraph{STORM.} On Pong, the marked agents and clean controls start from the owner's trained agent
(\cref{app:moretasks}).

\paragraph{TWISTER.} TWISTER trains for $60{,}000$ steps with the bonus from step $30{,}001$ and then
for $12{,}000$ steps with the bonus throughout. The bonus is the running return range up to the cap
in \cref{tab:arch}, and the range reaches this cap in all reported runs.

\paragraph{HI.} HI denoises segments of $32$ frames and uses a reference scale of $1{,}500$ game
points. It trains for $300$ epochs with the bonus from epoch $101$ and then for $60$ epochs with the
bonus throughout.

\paragraph{Dreamer~4 rollouts.} The context of Dreamer~4 holds up to $16$ frames, and imagined
rollouts start from $8$-frame contexts of eight recorded real episodes, four of them with uniformly
random actions.

\paragraph{Dreamer~4 bonus.} The alignment of \cref{eq:continuous} uses $\tau=0.2$, and the bonus of
\cref{app:architectures} averages it over $L=16$ actions sampled from the agent's policy. The key
draws the reward magnitudes $r_i$ from the $256$ largest of $4{,}096$ recorded rewards. The
multiplier $\eta$ is the adaptive part of the bonus in \cref{tab:arch}. It starts at $\eta=1.0$, and
after every update it becomes
\begin{equation*}
\eta\leftarrow\operatorname{clip}\bigl(\eta\,(1.15\,\sigma_{\mathrm{adv}}/\sigma_{\mathrm{bonus}})^{0.1},\,0.1,\,8\bigr),
\end{equation*}
where $\sigma_{\mathrm{bonus}}$ is the standard deviation of the bonus return and $\sigma_{\mathrm{adv}}$
that of the task advantage in the training batch. The multiplier grows while the spread of the bonus
return is below $1.15$ times the spread of the task advantage and shrinks while it is above. The KL
weight that keeps the agent's policy near the behavior-cloning head is $0.03$, for marked agents and
clean controls alike.

\subsection{Environment}

Every training run and audit used one NVIDIA A100-SXM4 GPU with $40$ or $80$\,GB under Ubuntu
$22.04.5$. The published implementations need incompatible versions, so we use
Python/PyTorch/CUDA $3.10.19$/$2.4.1$/$12.1$ for DRAMA, STORM and TWISTER, $3.10.12$/$2.8.0$/$12.8$
for Dreamer~4, and $3.12.12$/$2.11.0$/$12.8$ for HI.

\section{Empirical Calibration of the Wrong-Key Null}
\label{app:calibration}

An ownership test must flag an agent that never saw the owner's key with probability at most
$\alpha$. We check whether the wrong-key null of \cref{sec:detect} meets this requirement, first by an
exchangeability argument and then empirically on the clean controls of all settings. The $p$-values
of the clean controls follow the uniform distribution that a calibrated test predicts.

\paragraph{Why the null is calibrated.} A clean control never saw the owner's key, so for this agent
the owner's key is one more random key. Its statistic $T_0$ under the owner's key is then
exchangeable with the $B$ statistics $T_j$ under the wrong keys, and the rank of $T_0$ among these
$B+1$ statistics is uniform. The one-sided add-one $p$-value
$p=(1+\sum_j\mathbf 1\{T_j\ge T_0\})/(B+1)$ is therefore uniform on
$\{1/(B+1),2/(B+1),\dots,1\}$, and ties between statistics only make $p$ larger. The test therefore
flags a clean agent at level $\alpha$ with probability at most $\alpha$.

\begin{figure}[t]
\centering
\includegraphics[width=\columnwidth]{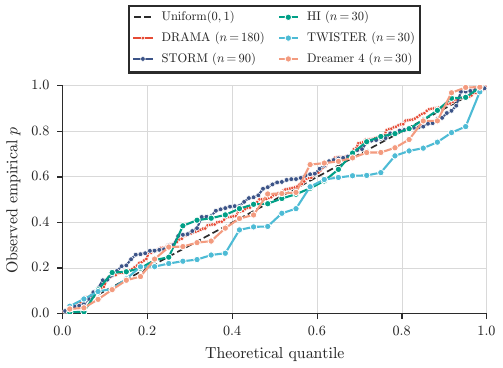}
\caption{\textbf{Empirical calibration of the wrong-key null.} Quantiles of the direct-audit
$p$-values of the $360$ clean controls against $\mathrm{Uniform}(0,1)$, one trace per world model.
$n$ is the number of clean controls of the world model. A calibrated null lies on the diagonal.}
\label{fig:calibration}
\end{figure}

\paragraph{Setup.} We test this prediction on $360$ clean controls, $30$ from each of twelve
settings: five in \cref{tab:main}, two in \cref{tab:moretasks} and five in \cref{tab:dynamics}. Each
clean control is audited under the key of its seed-matched marked agent with $B=20{,}000$ wrong keys.
\Cref{fig:calibration} plots the quantiles of the direct-audit $p$-values against
$\mathrm{Uniform}(0,1)$, with one trace per world model, from $180$ clean controls for DRAMA, $90$
for STORM and $30$ each for TWISTER, HI and Dreamer~4. A calibrated null lies on the diagonal.

\paragraph{Direct audit.} The direct-audit $p$-values follow the uniform distribution. Their mean is
$.519$, against $.500$ under uniformity. Exactly $18$ $p$-values lie at or below $.05$, as many as
uniformity predicts, and none lies at or below $.001$. A Kolmogorov-Smirnov test against
$\mathrm{Uniform}(0,1)$ does not reject ($p=.42$). The traces of all five world models follow the
diagonal (\cref{fig:calibration}). The TWISTER trace lies below the diagonal over part of the range,
with more small $p$-values than under uniformity, but its own Kolmogorov-Smirnov test does not reject
($p=.48$).

\paragraph{Trajectory audit.} The trajectory audit of the same agents gives a similar result. The
mean $p$-value is $.524$, and the numbers of $p$-values at or below $.05$ and $.01$ are close to those
that uniformity predicts. None lies at or below $.001$. The Kolmogorov-Smirnov test against
$\mathrm{Uniform}(0,1)$ gives $p=.08$.

\paragraph{Summary.} Under both audits, the $p$-values of the clean controls agree with the uniform
distribution that a calibrated null predicts. This check has a limited resolution, however. With
$360$ audits, the expected number of $p$-values at most $.001$ is only $0.36$, so the check cannot
confirm calibration at the level $\alpha=.001$ of the main tables. For that level we report the
observed false-positive counts (\cref{tab:fpr}) rather than a nominal error guarantee.

\section{Extension to Multi-Customer Setting}
\label{app:multicustomer}

An owner who serves one world model to many customers gives each customer its own key, and an audit
must then attribute a suspect agent to the right customer. We evaluate this setting with one key per
marked agent. Serving many customers adds only a small cost per customer. Each marked agent is
detected under its own key in all but one audit and is rarely flagged under another customer's
key.

\paragraph{Serving many customers.} One frozen world model serves every customer. Each customer $c$
has its own key $k_c$ and therefore its own anchor set $\mathcal W^{k_c}$. For customer $c$, the
owner's serving code rewrites an imagined transition only when $g_{k_c}(z,a)=1$, and it uses only
$\mathcal W^{k_c}$. No customer needs its own training, checkpoint or copy of the world model. Each
customer adds $n$ stored anchor latents, with $n\le1{,}536$ in every reported setting. For each
imagined transition, serving finds the anchor region of \cref{eq:assign} among the $n$ regions of the
customer. For latent dimension $d$, this search takes $O(nd)$ arithmetic operations, orders of
magnitude less than one step of the world model.

\paragraph{Results.} Each world model serves $30$ customers, one for each of its marked agents. We
audit every marked agent at $\alpha=.001$ under its own key and under the keys of three other
customers (\cref{tab:keycap}). Under its own key, both audits detect every marked agent on all five
world models, except one DRAMA agent in the trajectory audit. This is the same agent that the
trajectory audit misses in \cref{tab:main}. Under the keys of other customers, no agent is flagged on
DRAMA, TWISTER, HI and Dreamer~4. STORM has one flag in the direct audit and two in the trajectory
audit. If both audits must reject, $1$ of $450$ tests attributes an agent to another customer. The
owner therefore needs neither a new detector nor a separate world model for each customer.

\paragraph{Why other keys rarely flag an agent.} For an agent served under one key, the key of
another customer acts as one more wrong key. Independent keys have overlapping anchor regions. The
radii of one key are calibrated so that its regions hold about a fraction of the sampled latent
states equal to the coverage target, with each region counted separately. The anchor latents of a
second key therefore fall inside these regions about as often as this target. On DRAMA, at coverage
$0.10$, this happens for $26$ of $256$ anchor latents. Serving has no conflict, because each customer receives only transitions rewritten
with its own anchor set. The overlap also does not bias the audit. With discrete actions, the anchor
actions of the key $k_{c'}$ of another customer $c'$ are drawn uniformly and independently of the
agent's policy $\pi_c$ of customer $c$. Hence
$\mathbb E_{k_{c'}}[T_{k_{c'}}^{\mathrm{dir}}(\pi_c)]=1/|\mathcal A|$ exactly, whatever the shape of
$\pi_c$. The key $k_{c'}$ thus behaves like a wrong key, its $p$-value is approximately uniform, and
each test flags an agent at a rate of about $\alpha$. The overlap changes only the variance of the
statistic, which the suspect's own wrong-key null already estimates (\cref{sec:detect}). With $C$
customers, the auditor scores a suspect under all $C$ keys and tests each key at level $\alpha/C$,
with a Bonferroni or Holm correction.

\section{Observation Audit}
\label{app:obsaccess}

A deployed agent is usually reachable only through the frames it receives as input. We therefore
evaluate the observation audit, in which the auditor shows frames to the agent and records the
actions it samples, and test whether an attacker defeats it by adapting the agent's encoder. Across the five world models, this
audit detects $147$ of $150$ marked agents and flags none of the $150$ clean controls at
$\alpha=.001$ (\cref{tab:obsaccess}). Most marked agents stay detected when an attacker fine-tunes the
encoder.

\subsection{Anchor Observations and Audit}

The audit needs an anchor observation $o_i^k$ for each anchor latent $z_i^k$, and the world models
obtain it in the two ways of \cref{sec:stricter}.

\paragraph{Recorded observations.} Recorded observations serve when the anchor latents are encodings
of recorded real frames. On Dreamer~4, each anchor latent is the internal state of the dynamics model
after up to $16$ recorded real frames, and the auditor replays these frames through the served
encoder and dynamics model. On DRAMA, a dedicated setting provides recorded observations. It keeps the
task, the bonus, the number of anchor latents and the training budget of the DRAMA setting in
\cref{tab:hyper}. Each anchor latent is the encoding of a recorded clip of $8$ real frames from the
owner's replay buffer, and the radii are recalibrated every $2{,}000$ iterations on the latent states
that the agent visits. Clean controls train without the bonus and are audited with the anchor set of
their matching marked agent.

\paragraph{Decoded observations.} Decoded observations serve on STORM, TWISTER and HI, whose anchor
latents come from imagined rollouts. The auditor decodes each anchor latent with the served decoder
and shows the frame to the agent, and no agent is retrained. On DRAMA, decoded observations fail. A
DRAMA agent would receive a static clip of $4$ decoded frames with no-op actions, but these frames
encode back inside the region of their own anchor latent in only $41.9\%$ of the cases, and the audit
then detects $10$ of $30$ marked agents. For DRAMA we report the dedicated setting.

\paragraph{Input normalizer on DRAMA.} The input normalizer of a DRAMA agent is not stored with the
agent, so each audit must set it. The direct and trajectory audits fix it on imagined latent states of
the served world model, and the observation audit lets it adapt to the frames it shows.

\paragraph{Audit statistic.} The auditor computes $\hat T_k^{\mathrm{obs}}$ of \cref{sec:stricter} with
$S=256$ sampled actions per anchor observation. The same statistic under $20{,}000$ wrong keys gives
the one-sided add-one $p$-value of \cref{sec:detect}.

\begin{table}[t]
\centering
\footnotesize
\setlength{\tabcolsep}{3pt}
\caption{\textbf{Observation audit} at $\alpha=.001$, with $30$ marked agents and $30$ clean controls per world model. Performance is defined as in \cref{tab:main}.}
\label{tab:obsaccess}
\begin{tabular}{@{}lllccc@{}}
\toprule
Model & Task & Frames & TPR & FPR & Perf. \\
\midrule
DRAMA & MsPacman & real & $29/30$ & $0/30$ & $103.2\%$ \\
STORM & MsPacman & decoded & $30/30$ & $0/30$ & $104.3\%$ \\
TWISTER & MsPacman & decoded & $29/30$ & $0/30$ & $100.3\%$ \\
HI & CrazyClimber & decoded & $29/30$ & $0/30$ & $99.2\%$ \\
Dreamer~4 & Button Press & real & $30/30$ & $0/30$ & $95.9\%$ \\
\bottomrule
\end{tabular}
\end{table}

\subsection{Results}

The three misses are one marked agent each on DRAMA, TWISTER and HI, and the HI
miss is also the weakest marked agent of that setting under the direct audit. The decoded frames of
HI and TWISTER return to their anchor regions. On these two models, $99.6\%$ and $99.8\%$ of the
decoded frames encode back inside the region of their own anchor latent. On HI the anchor-action
frequency is the same on decoded frames as at the anchor latents ($.191$ and $.192$). STORM and
TWISTER agents condition on a history of frames, which an imagined anchor latent does not store. The
auditor therefore shows STORM agents the decoded frame alone and repeats it as the history for
TWISTER agents. The anchor-action frequency then drops from $.65$ to $.43$ for STORM and from $.197$
to $.162$ for TWISTER, but every marked STORM agent still reaches the smallest attainable $p$-value.

\subsection{Encoder Adaptation}

An attacker may keep training its copy of the served encoder, so that the latent states of the
frames move away from the anchor regions. We test this attack on the dedicated DRAMA setting. The attacker fine-tunes the encoder with the world model's reconstruction
loss on $17{,}000$ of $20{,}000$ frames it collects, at learning rate $10^{-4}$, with the sequence
model and the agent frozen. This attack assumes that the attacker holds the full served world model,
which is more than the threat model grants.

On the $3{,}000$ remaining frames, the cosine similarity
between adapted and served latent states falls to between $.43$ and $.72$. Still, most marked agents
stay detected at every budget, and no adapted clean control is flagged (\cref{tab:encoderft}). The mean anchor-action frequency falls from $.23$ to $.19$, against a
wrong-key level of $.11$. The agent learned its keyed preference over a whole anchor region, so the
preference keeps its margin over the wrong keys. Performance is measured over $100$ episodes per
agent.

\begin{table}[t]
\centering
\small
\setlength{\tabcolsep}{3pt}
\caption{\textbf{Observation audit after the attacker adapts the encoder}, DRAMA on MsPacman at $\alpha=.001$. The clean controls receive the same encoder fine-tuning. Marked and clean performance are the mean returns of the adapted marked agents and clean controls, as a percentage of the mean return of the $30$ unattacked clean controls.}
\label{tab:encoderft}
\begin{tabular}{@{}lcccc@{}}
\toprule
\twolinel{Encoder\\updates} & Detected & FPR & \twoline{Marked\\performance} & \twoline{Clean\\performance} \\
\midrule
$1{,}000$ & $27/30$ & $0/30$ & $79.9\%$ & $60.1\%$ \\
$5{,}000$ & $25/30$ & $0/30$ & $75.7\%$ & $73.6\%$ \\
$20{,}000$ & $26/30$ & $0/30$ & $70.6\%$ & $70.6\%$ \\
$50{,}000$ & $26/30$ & $0/30$ & $72.5\%$ & $66.0\%$ \\
$100{,}000$ & $26/30$ & $0/30$ & $71.8\%$ & $74.5\%$ \\
\bottomrule
\end{tabular}
\end{table}

\section{Detection Cost}
\label{app:auditcost2}

An owner may audit many suspect agents, so the cost of one audit matters. We time both audits for the
DRAMA MsPacman configuration of \cref{tab:hyper} on one A100 and compare each with the training of one
marked agent. The direct audit takes $4.5\times10^{-7}$ of this training time and the trajectory audit
$4.7\times10^{-4}$ (\cref{tab:auditcost}).

\paragraph{Direct audit.} The direct audit evaluates the agent's policy at the $256$ anchor latents
in one batched forward pass, draws $256$ actions at each and never advances the world model. This
takes $1.4$ ms, and scoring the $20{,}000$ wrong keys takes another $1.2$ ms.

\paragraph{Trajectory audit.} The trajectory audit rolls out the agent in $24$ batches of $1{,}024$
imagined rollouts of $16$ steps, which take $2.8$ seconds. The test of
membership in the anchor regions adds $29$ milliseconds, and the wrong-key null adds $2.9$
milliseconds. The wrong-key masks depend only on the keys, so they are computed once, in $25$
seconds on a CPU, and reused for every suspect.

\paragraph{Serving cost.} Serving the watermark adds $1.4\%$ to the time of one imagined step, or
$96$ nanoseconds per transition, and the anchor set occupies $1.6$ megabytes.

\begin{table}[t]
\centering
\footnotesize
\setlength{\tabcolsep}{3pt}
\caption{\textbf{Audit cost against training cost}, DRAMA on MsPacman with $256$ anchors, measured on one A100. Queries counts the latent states at which the agent is evaluated. Time includes the wrong-key null.}
\label{tab:auditcost}
\begin{tabular}{@{}l@{\hspace{5pt}}c@{\hspace{5pt}}c@{\hspace{5pt}}c@{\hspace{5pt}}c@{}}
\toprule
 & Model steps & Queries & Time & Fraction \\
\midrule
Train one agent & $40$k iters & \mbox{--} & $100$ min & $1$ \\
Direct audit & $0$ & $256$ & $2.7$ ms & $4.5\times10^{-7}$ \\
Trajectory audit & $393{,}216$ & $393{,}216$ & $2.83$ s & $4.7\times10^{-4}$ \\
\bottomrule
\end{tabular}
\end{table}

\section{Further Tasks on STORM}
\label{app:moretasks}

To test whether the reward-based embedding depends on the task, we evaluate STORM on two further
Atari games, Pong and Frostbite, with $30$ marked agents and $30$ clean controls per game. Both audits
detect every marked agent and flag no clean control on both games.
Pong needs one change to the protocol. Agents trained from scratch inside the frozen model do not
learn to win. The marked and the clean Pong agents therefore start from the owner's own trained agent
and are then trained inside the frozen model, the marked agents with the bonus and coverage of
\cref{tab:hyper}. All $60$ Pong agents win.
\Cref{tab:moretasks} reports both audits at $\alpha=.001$.

\begin{table}[t]
\centering
\footnotesize
\caption{\textbf{Reward-based embedding on STORM for two further tasks.} TPR is computed over $30$ marked agents and FPR over $30$ clean controls per task at $\alpha=.001$, with each agent calibrated against its own wrong-key null.}
\label{tab:moretasks}
\begin{tabular}{@{}lcccc@{}}
\toprule
 \multirow{2}{*}{Task} & \multicolumn{2}{c}{Direct audit} & \multicolumn{2}{c}{Trajectory audit} \\
\cmidrule(lr){2-3}\cmidrule(l){4-5}
& TPR & FPR & TPR & FPR \\
\midrule
Pong & $30/30$ & $0/30$ & $30/30$ & $0/30$ \\
Frostbite & $30/30$ & $0/30$ & $30/30$ & $0/30$ \\
\bottomrule
\end{tabular}
\end{table}

\section{Reward-Bonus Ablation}
\label{app:ablation}
The bonus $\beta$ sets the strength of the reward-based embedding (\cref{sec:method-reward}). A larger
bonus makes the watermark easier to detect but can cost task performance. We vary $\beta$ on HI
CrazyClimber to measure this trade-off. The bonus $0.02$ of \cref{tab:main} is the smallest tested bonus that
detects every marked agent, and it also gives the highest performance.

\textbf{Setup.} We use HI on CrazyClimber and train ten marked agents for each of the five bonuses in
\cref{tab:dose-ablation}, from $0.005$ to $0.04$. The key, the anchor latents, the target activation rate
and the training budget are the same for every bonus. A marked agent counts as detected when both the
direct and the trajectory audit reject, and we report the TPR at $\alpha=.01$ and $\alpha=.001$. Because
the anchor latents do not depend on the bonus, every row uses the $30$ clean controls of the HI setting
in \cref{tab:main} for the FPR. Performance is the mean real-environment return of the marked agents as a
percentage of the mean return of ten seed-matched clean controls trained for the sweep.

\textbf{Detection.} Detection grows with the bonus. Bonus $0.005$ detects none of the ten marked agents,
and bonus $0.01$ detects $6/10$ at $\alpha=.01$ and $5/10$ at $\alpha=.001$. The smallest bonus that
gives detection on HI therefore lies between $0.005$ and $0.01$. Bonuses $0.02$, $0.03$ and $0.04$ detect
all ten marked agents at both levels. No clean control is flagged at any bonus, neither among the $30$
clean controls of \cref{tab:main} nor among the ten seed-matched clean controls of the sweep.

\textbf{Performance.} Bonus $0.02$ gives the highest performance, $106.4\%$. The two smaller bonuses give
$101.0\%$ and $101.5\%$, and bonus $0.03$ gives $103.7\%$. Bonus $0.04$ lowers performance to $89.7\%$.

\textbf{Choice of the bonus.} On HI, bonus $0.02$ is the smallest bonus that detects every marked agent,
and it also gives the highest performance. Larger bonuses add no detection and lower performance. This
supports the choice of $\beta=0.02$ for HI in \cref{tab:main}.

\begin{table}[t]
\centering
\footnotesize
\caption{\textbf{Reward-bonus ablation for HI on CrazyClimber.} Detection requires both the direct and the trajectory audit. Performance is relative to the ten matched clean controls of the sweep.}
\label{tab:dose-ablation}
\setlength{\tabcolsep}{4pt}
\begin{tabular}{@{}lcccc@{}}
\toprule
\multirow{2}{*}{Bonus} & \multicolumn{2}{c}{TPR} & FPR & Performance \\
\cmidrule(lr){2-3}\cmidrule(lr){4-4}\cmidrule(lr){5-5}
& $\alpha{=}.01$ & $\alpha{=}.001$ & $\alpha{=}.001$ & Mean $\pm$ s.d. \\
\midrule
$0.005$ & $0/10$  & $0/10$  & $0/30$ & $101.0 \pm 10.3$ \\
$0.01$  & $6/10$  & $5/10$  & $0/30$ & $101.5 \pm 12.8$ \\
$0.02$  & $10/10$ & $10/10$ & $0/30$ & $106.4 \pm 11.1$ \\
$0.03$  & $10/10$ & $10/10$ & $0/30$ & $103.7 \pm 13.6$ \\
$0.04$  & $10/10$ & $10/10$ & $0/30$ & $89.7 \pm 13.2$ \\
\bottomrule
\end{tabular}
\end{table}

\section{Extended Robustness Evaluation}
\label{app:robustness}
\label{app:reencode}

A customer who knows the mechanism but not the key may try to remove the watermark. We evaluate such removal attacks at three stages: during the training of the agent, at the deployment of the finished agent, and in further training of the finished agent.
No clean control is flagged under any attack, and only long fine-tuning or strong regularizers that smooth or flatten the agent's action distribution remove the watermark from most agents.

All experiments extend \cref{sec:analysis} and use the DRAMA row of \cref{tab:main}, MsPacman with the reward-based embedding.
A marked agent counts as detected, and a clean control as flagged, when both the direct audit and the trajectory audit reject at $\alpha=.001$.
Where a table reports FPR or flagged clean controls, these clean controls received the same attack as the marked agents.
Performance is the mean real-environment return of the attacked marked agents as a percentage of the mean return of a clean reference group that each caption or paragraph names.

\subsection{During Training}

\begin{table}[t]
\centering
\footnotesize
\setlength{\tabcolsep}{3pt}
\caption{\textbf{Customers who filter the served reward or change the training recipe.} The row of the reward filter has $20$ marked agents, and its performance is relative to the unattacked clean controls of the same seeds. Every other row has five marked agents, and its performance is relative to the clean controls of the DRAMA row of \cref{tab:main}.}
\label{tab:customers}
\begin{tabular}{@{}p{0.50\columnwidth}cc@{}}
\toprule
Customer & Detected & Performance \\
\midrule
Reward filter, $3$ s.d. & $20/20$ & $95.3\%$ \\
Reward cap at the $99$th percentile & $5/5$ & $107.4\%$ \\
Imagination horizon $8$ & $5/5$ & $107.0\%$ \\
Actor width $128$ & $5/5$ & $91.5\%$ \\
Actor width $512$ & $5/5$ & $102.6\%$ \\
\bottomrule
\end{tabular}
\end{table}

\paragraph{Reward filter and reward cap.}
The attacker filters the served reward so that the keyed reward bonus no longer shapes its agent (\cref{tab:customers}). The reward filter of \cref{sec:analysis} replaces every reward in an imagined batch that lies more than three batch standard deviations from the batch mean by the batch mean, and the reward cap clips the served reward at its $99$th percentile.
All marked agents stay detected, at $95.3\%$ and $107.4\%$ performance, and none of the $20$ clean controls trained with the reward filter is flagged.

\paragraph{Reward clipping and scaling.}
The attacker clips the served reward to $[0,1]$ or scales it by $0.1$, which also scales the keyed bonus (\cref{tab:generality}).
Clipping leaves $10/10$ agents detected at $88.2\%$ of the performance of the matched clean controls, and scaling leaves $8/10$ detected at $98.4\%$.

\begin{table}[t]
\centering
\footnotesize
\setlength{\tabcolsep}{2.5pt}
\caption{\textbf{Variations of the customer's learner and recipe.} Each row changes one setting of the standard recipe, which uses a bonus of $2.0$, $256$ anchor latents, $40{,}000$ iterations, a discount of $.985$ and an imagination horizon of $16$. Each row has ten marked agents and ten matched clean controls trained under the same variation. Perf.\ vs matched compares the marked agents with the matched controls, and Matched vs standard compares the matched controls with the standard clean controls of the DRAMA row of \cref{tab:main}.}
\label{tab:generality}
\begin{tabular}{@{}lcccc@{}}
\toprule
Variation & Detected & \twoline{Clean\\flagged} & \twoline{Perf.\ vs\\matched} & \twoline{Matched vs\\standard} \\
\midrule
PPO learner & $10/10$ & $0/10$ & $94.7\%$ & $131.6\%$ \\
Action mixing $.10$ & $9/10$ & $0/10$ & $92.3\%$ & $104.3\%$ \\
Discount $.95$ & $10/10$ & $0/10$ & $93.7\%$ & $44.0\%$ \\
Imagination horizon $32$ & $10/10$ & $0/10$ & $96.4\%$ & $120.1\%$ \\
Half training budget & $9/10$ & $0/10$ & $98.9\%$ & $87.5\%$ \\
Second world model & $8/10$ & $0/10$ & $99.0\%$ & $52.6\%$ \\
Reward clipped to $[0,1]$ & $10/10$ & $0/10$ & $88.2\%$ & $97.3\%$ \\
Reward scaled by $0.1$ & $8/10$ & $0/10$ & $98.4\%$ & $112.2\%$ \\
\bottomrule
\end{tabular}
\end{table}

\paragraph{Learner and recipe.}
An attacker may train with a learner or recipe other than ours, in the hope that the keyed preference does not form. It replaces the lambda-return actor-critic by PPO, lowers the discount, halves the training budget, or changes the imagination horizon or the actor width (\cref{tab:customers,tab:generality}).
All marked agents stay detected except one of ten under the half training budget. Detection holds even under the discount of $.95$, which lowers the return of the matched clean controls to $44.0\%$ of the standard recipe.

\paragraph{Action mixing.}
Uniform action mixing blends a uniform action distribution into the agent's policy during training. It leaves $9/10$ agents detected at $92.3\%$ of the performance of the matched clean controls.

\paragraph{Second served world model.}
A second served world model is trained on different data and has its own anchor set. It leaves $8/10$ agents detected, although the clean controls trained in it reach only $52.6\%$ of the performance of the standard recipe.
Over all eight variations of \cref{tab:generality}, $74/80$ marked agents are detected on both audits, $75/80$ on the trajectory audit alone, and $0/80$ clean controls are flagged, at $88.2\%$ to $99.0\%$ of the performance of the matched clean controls. Detection therefore does not depend on our learner or recipe.

\begin{table}[t]
\centering
\footnotesize
\setlength{\tabcolsep}{2.5pt}
\caption{\textbf{Regularizers applied throughout the customer's training.} The matched clean controls train under the same regularizer as the marked agents, and FPR counts the flagged matched controls. Perf.\ vs matched compares the marked agents with the matched controls, and Matched vs standard compares the matched controls with the standard clean controls of the DRAMA row of \cref{tab:main}.}
\label{tab:regularizers}
\begin{tabular}{@{}lcccc@{}}
\toprule
Regularizer & Detected & FPR & \twoline{Perf.\ vs\\matched} & \twoline{Matched vs\\standard} \\
\midrule
Rarity entropy & $5/5$ & $0/5$ & $100.6\%$ & $124.2\%$ \\
Entropy coeff.\ $.003$ & $16/20$ & $0/20$ & $99.4\%$ & $123.9\%$ \\
Entropy coeff.\ $.01$ & $2/5$ & $0/5$ & $95.4\%$ & $124.1\%$ \\
Latent noise $.03$ & $17/20$ & $0/20$ & $99.9\%$ & $105.5\%$ \\
Latent noise $.3$ & $1/5$ & $0/5$ & $122.5\%$ & $58.8\%$ \\
\bottomrule
\end{tabular}
\end{table}

\paragraph{Entropy regularization.}
A stronger attacker trains under a regularizer from the first iteration, so that the agent's action distribution becomes flatter or smoother across latent states (\cref{tab:regularizers}). A larger entropy coefficient keeps the agent's action distribution flatter, so that a sharp preference inside an anchor region is harder to learn. The attacker raises the default coefficient of $.0003$ ten times, to $.003$ as in \cref{tab:robustness}, or to $.01$.
At $.003$, $16/20$ agents stay detected at $99.4\%$ of the performance of the matched clean controls, and at $.01$ only $2/5$ do.
The direct audit alone still detects $19/20$ agents at $.003$ and $4/5$ at $.01$. A flatter action distribution keeps the keyed preference but samples the anchor action less often, which weakens the trajectory audit.

\paragraph{Rarity entropy.}
Rarity entropy adds an entropy bonus $33$ times larger on the rarest tenth of the latent states. It leaves all five agents detected at $100.6\%$ of the performance of the matched clean controls.

\paragraph{Latent noise.}
Latent noise adds Gaussian noise of a fixed standard deviation to the latent states in every update of the agent, so that the agent cannot rely on the exact location of an anchor region. At a standard deviation of $.03$, $17/20$ agents stay detected at $99.9\%$ of the performance of the matched clean controls. At $.3$ only $1/5$ does, but the matched clean controls then reach only $58.8\%$ of the performance of the standard clean controls.

A regularizer that removes the embedding during training thus either costs a clean agent trained under it about $40\%$ of its performance or leaves the keyed preference visible to the direct audit.

\subsection{Deployment}

\begin{table}[t]
\centering
\footnotesize
\setlength{\tabcolsep}{3pt}
\caption{\textbf{Edits of the finished agent at deployment.} FPR counts the $20$ clean controls flagged after the same edit.}
\label{tab:deploy}
\begin{tabular}{@{}p{0.46\columnwidth}ccc@{}}
\toprule
Edit & Detected & FPR & Performance \\
\midrule
Temperature $1.5$ & $20/20$ & $0/20$ & $102.2\%$ \\
$\epsilon$-greedy $.1$ & $20/20$ & $0/20$ & $99.0\%$ \\
Probability cap $.9$ & $20/20$ & $0/20$ & $98.9\%$ \\
Tie scrub $.5$ & $20/20$ & $0/20$ & $100.3\%$ \\
Weight noise $.4$ & $19/20$ & $0/20$ & $93.5\%$ \\
Pruning $50\%$ & $19/20$ & $0/20$ & $102.7\%$ \\
Quantization $3$ bit & $19/20$ & $0/20$ & $96.1\%$ \\
\bottomrule
\end{tabular}
\end{table}

\paragraph{Sampling edits.}
An attacker who does not train further can change how the finished agent samples actions before it deploys the agent (\cref{tab:deploy}). It raises the temperature, adds $\epsilon$-greedy exploration, caps the action probability, or scrubs ties. Every sampling edit leaves all $20$ agents detected.

\paragraph{Weight edits.}
The attacker can also add noise to the weights of the agent, prune them or quantize them, with weight pruning and weight quantization defined as in \cref{sec:analysis}. Each weight edit leaves $19/20$ agents detected.

No deployment edit flags a clean control, and performance stays between $93.5\%$ and $102.7\%$, so edits that keep the agent usable do not remove the embedding.

\subsection{Further Training}

Every attack in this subsection keeps training the finished agent in the owner's unmarked world
model. The owner never releases this model, so a customer cannot run these attacks in practice. We
evaluate them as an extreme case that measures how much further training an attacker with the
unmarked world model would need to remove the watermark.

\begin{table}[t]
\centering
\footnotesize
\setlength{\tabcolsep}{3pt}
\caption{\textbf{Clean-reward fine-tuning in the unmarked world model.} The last two rows report the clean controls of the first ten pairs after the same fine-tuning.}
\label{tab:ftladder}
\begin{tabular}{@{}lcccc@{}}
\toprule
Iterations & $5{,}000$ & $10{,}000$ & $20{,}000$ & $40{,}000$ \\
\midrule
Detected & $15/20$ & $9/20$ & $1/20$ & $0/20$ \\
Performance & $111.0\%$ & $115.2\%$ & $121.3\%$ & $128.8\%$ \\
FPR & $0/10$ & $0/10$ & $0/10$ & $0/10$ \\
Performance, clean controls & $112.2\%$ & $108.9\%$ & $118.1\%$ & $122.9\%$ \\
\bottomrule
\end{tabular}
\end{table}

\paragraph{Clean-reward fine-tuning.}
An attacker who holds the owner's unmarked world model keeps training the finished agent there with the clean task reward and no real-environment data, as in \cref{sec:analysis} (\cref{tab:ftladder}). We fine-tune the first $20$ of the $30$ marked agents of \cref{tab:robustness}, which were trained for $40{,}000$ iterations, so the largest of the four budgets equals the original training budget.
Detection falls from $15/20$ at $5{,}000$ iterations to $1/20$ at $20{,}000$ and $0/20$ at $40{,}000$. The clean controls are never flagged and gain performance as well ($112.2\%$ to $122.9\%$), so the gain of the marked agents comes from the extra training.
Clean-reward fine-tuning thus removes the embedding once its budget reaches half of the original training, but only for an attacker who has the unmarked world model.

\begin{table}[t]
\centering
\footnotesize
\setlength{\tabcolsep}{3pt}
\caption{\textbf{Regularized further training in the unmarked world model.} For the first three rows, $10$ clean controls received the same further training, and none is flagged. The last two rows have no clean controls.}
\label{tab:thiefattacks}
\begin{tabular}{@{}p{0.55\columnwidth}cc@{}}
\toprule
Regularizer & Detected & Performance \\
\midrule
Self-smoothing, $5{,}000$ updates & $19/20$ & $108.8\%$ \\
Rarity entropy, $5{,}000$ updates & $15/20$ & $116.7\%$ \\
Adversarial smoothing $\epsilon=.01$ & $2/10$ & $95.8\%$ \\
Adversarial smoothing $\epsilon=.03$ & $0/10$ & $44.8\%$ \\
Adversarial smoothing $\epsilon=.1$ & $0/10$ & $28.1\%$ \\
\bottomrule
\end{tabular}
\end{table}

\paragraph{Self-smoothing and rarity entropy.}
The same attacker can add a regularizer to the further training to remove the embedding with a smaller budget (\cref{tab:thiefattacks}). Self-smoothing adds a KL penalty toward the agent's own flattened action distribution, and rarity entropy is defined as during training.
Over $5{,}000$ updates, they leave $19/20$ and $15/20$ agents detected.

\paragraph{Adversarial smoothing in the unmarked world model.}
Adversarial latent smoothing trains the agent to give the same action distribution at a latent state and at a perturbed latent state. The perturbation is one signed gradient step that moves each coordinate by $\epsilon$ times the standard deviation of that coordinate in the batch. At $\epsilon=.01$, two of ten agents stay detected at a performance of $95.8\%$. At larger $\epsilon$ none does, but performance falls to $44.8\%$ and $28.1\%$.
Of the added regularizers, only adversarial latent smoothing removes the watermark from most agents, and at its stronger settings the agent keeps less than half of its performance.

\section{Absorption During Agent Training}
\label{app:absorption}

A customer might try to avoid the watermark by stopping training before the agent absorbs it. We
therefore follow marked agents through training and measure when they become detectable and how well
they perform at that point. The watermark is absorbed long before the agent performs well, so a
customer who stops early enough to avoid it keeps an agent that has not learned the task.

\begin{figure}[t]
\centering
\includegraphics[width=\columnwidth]{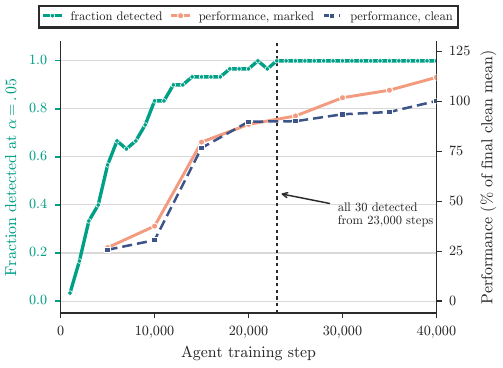}
\caption{\textbf{Absorption of the watermark during agent training.} The left axis gives the fraction of the $30$ marked DRAMA agents detected at $\alpha=.05$. The right axis gives the mean return of the marked agents and clean controls relative to the final clean mean.}
\label{fig:absorption}
\end{figure}

\paragraph{Setup.} We follow the $30$ marked agents of the DRAMA setting of \cref{tab:main}
(\cref{fig:absorption}). During the $40{,}000$ training steps of each agent, a monitor applies the
direct audit every $1{,}000$ steps. The monitor is coarser than the final audit. It samples $256$
actions per anchor latent and uses $60$ wrong keys. Its $p$-value is the fraction of these wrong keys
whose statistic is at least that of the owner's key, and an agent counts as detected when this
fraction is at most $.05$. Because this $p$-value moves in steps of $1/60$, we report the curve at
$\alpha=.05$ rather than at the level of the main tables.

\paragraph{Detection.} The fraction of detected agents rises quickly (\cref{fig:absorption}). More than
half of the agents are detected after one eighth of the training budget, and all $30$ from
$23{,}000$ steps to the end of training. Six agents are missed once after a first detection.

\paragraph{Performance.} The watermark is absorbed without a loss of performance.
\Cref{fig:absorption} also shows the mean real-environment return of the marked agents and of their
clean controls, measured every $5{,}000$ steps over $10$ episodes per agent. At every checkpoint the
marked agents are at most $1.4$ percentage points below the clean controls, and from $25{,}000$ steps
on they are above them. At the last checkpoint the marked agents reach $112.1\%$, against $110.9\%$
in \cref{tab:main}, which averages $20$ episodes per agent.

\paragraph{Early stopping.} The watermark is absorbed before the task is learned. At $5{,}000$
steps, when the monitor already detects $17$ of the $30$ agents, the marked agents reach only
$26.8\%$ of the final clean performance. At $10{,}000$ steps, $25$ agents are detected at $37.6\%$
of this performance. A customer who stops early enough to avoid detection therefore keeps an agent
that has not learned the task.

\begin{table}[t]
\centering
\footnotesize
\setlength{\tabcolsep}{4pt}
\caption{\textbf{Visibility of the reward-based watermark in the served stream.} Each row is one setting with one marked model and $200{,}000$ served transitions. Active is the percentage of transitions on which the watermark is active, and Bonus / s.d.\ is the bonus divided by the standard deviation of the served reward. The residual detector flags the transitions whose served reward lies farthest above the customer's own reward model, and its precision and recall are measured against the true activation indicator $g_k$. Random flags have a precision equal to the active fraction.}
\label{tab:visibility}
\begin{tabular}{@{}llcccc@{}}
\toprule
Model & Task & \twoline{Active\\(\%)} & \twoline{Bonus\\/ s.d.} & Precision & Recall \\
\midrule
DRAMA & MsPacman & $1.0$ & $0.47$ & $.04$ & $.03$ \\
STORM & MsPacman & $0.7$ & $0.48$ & $.02$ & $.03$ \\
STORM & Pong & $0.2$ & $0.86$ & $.00$ & $.01$ \\
STORM & Frostbite & $0.4$ & $0.64$ & $.06$ & $.14$ \\
Dreamer~4 & Button Press & $22.5$ & $0.90$ & $.53$ & $.02$ \\
\bottomrule
\end{tabular}
\end{table}

\section{Visibility of the Watermark to the Customer}
\label{app:visibility}

A customer who could locate the watermarked transitions in the served stream might try to filter
them out. We measure how well a customer can locate them and whether filtering removes the
watermark. On DRAMA, STORM and Dreamer~4 the customer cannot locate the watermark, and customers who
filter outlying served rewards on DRAMA still train detectable agents.

\paragraph{Setting.} For each setting, the clean agent of the setting rolls out $200{,}000$ served
transitions in one marked world model. The customer has no access to the key or to the clean world
model. It fits its own reward model $\hat r(z,a)$ on the served stream and flags
the transitions whose residual, the served reward minus $\hat r(z,a)$, lies above the $99$th
percentile. We score these flags against the true activation indicator $g_k$.

\paragraph{Results.} On DRAMA and on all three STORM tasks, the residual detector finds at most
$14\%$ of the watermarked transitions, and at most $6\%$ of its flags are correct
(\cref{tab:visibility}). The watermark is active on at most $1\%$ of the transitions there, and its
bonus is smaller than one standard deviation of the served reward, so it stays within the natural
spread of the reward. On Dreamer~4, where the watermark is active on a fifth of the transitions, the detector still
finds only $2\%$ of them.

\paragraph{Locating is not removing.} A customer who locates watermarked transitions and filters
their rewards does not remove the watermark. On DRAMA, every customer of \cref{tab:customers} who
caps or filters outlying served rewards still trains a detected agent ($25/25$).

\end{document}